\documentclass{IEEEjmw}

\usepackage{cite}

\usepackage[colorlinks,urlcolor=blue,linkcolor=blue,citecolor=blue]{hyperref}

\usepackage{color,array}

\usepackage{soul}

\usepackage{graphicx}
\usepackage{wrapfig}
\usepackage{subcaption}
\usepackage{booktabs}
\usepackage{algorithm,algpseudocode}

\usepackage{amsmath,amssymb}
\usepackage{xspace}
\usepackage[table,xcdraw]{xcolor}
\usepackage[normalem]{ulem}
\usepackage{bm}
\makeatletter
\DeclareRobustCommand\onedot{\futurelet\@let@token\@onedot}
\def\@onedot{\ifx\@let@token.\else.\null\fi\xspace}
\def\etal{~et~al\onedot}
\def\eg{e.g\onedot} 
\def\ie{i.e\onedot}

\makeatother

\def\clap#1{\hbox to 0pt{\hss #1\hss}}%
\def\initials#1{\protect\clap{\smash{\raisebox{1.4ex}{\tiny{\textsf{\textit{#1}}}}}}}%

\makeatletter
\newcommand{\EDIT}[4][]{\protect\@ifundefined{hidecomments}{%
  \strut{\color{#3}{\hspace{0pt}\protect\initials{#2}\protect\sout{#1}{~#4}}}%
  }{#4}}
\newcommand{\EDITTODO}[3]{\protect\@ifundefined{hidetodos}{%
  {\color{#2}{\hspace{0pt}\protect\initials{#1}\protect{#3}}}%
  }{}}
\newcommand{\NOTEboxed}[3]{\protect\@ifundefined{hidecomments}{%
  {\begin{center}\fbox{\parbox{0.97\linewidth}{\protect\EDIT{#1}{#2}{#3}}}\end{center}}%
  }{}}
\newcommand{\COMM}[3]{\protect\@ifundefined{hidecomments}{%
  {\protect\EDIT{#1}{#2}{#3}}%
  }{}}
\makeatletter
\newcommand{\DefAuthor}[2] 
{%
  \expandafter\newcommand\csname #1edit\endcsname[2][]{\protect\EDIT[##1]{#1}{#2}{##2}}
  \expandafter\newcommand\csname #1\endcsname[1]{\protect\COMM{#1}{#2}{[##1]}}
  \expandafter\newcommand\csname #1boxed\endcsname[1]{\NOTEboxed{#1}{#2}{##1}}
}

\makeatother

\newcommand{\bp}[1]{{\ensuremath{\boldsymbol #1}}}

\newcommand{\abs}[1]{ \left| #1 \right| }
\newcommand{\norm}[1]{ \left\| #1 \right\| }

\newcommand{\PD}[2]{\frac{\partial #1}{\partial #2} }

\def \cF {{\mathcal F}}
\def \cT {{\mathcal T}}
\def \cR {{\mathcal R}}

\makeatother

\definecolor{darkergreen}{rgb}{0.0,0.5,0.0}
\definecolor{darkerred}{rgb}{0.5,0.0,0.0}
\definecolor{darkerblue}{rgb}{0.0,0.0,0.7}
\DefAuthor{AK}{darkergreen}
\DefAuthor{MS}{darkerred}
\DefAuthor{PHB}{darkerred}
\usepackage{comment}

\jvol{00}
\jnum{XX}
\paper{1234567}
\pubyear{20XX}
\receiveddate{Month~XX, 20XX}
\accepteddate{Month~XX, 20XX}
\publisheddate{Month~XX, 20XX}
\currentdate{Month~XX, 20XX}
\doiinfo{JMW.20XX.Doi Number}

\begin{document}

\sptitle{Article Category}

\title{Automatic Calibration for mm-Wave MIMO-SAR Imaging via Inverse Simulation} 

\editor{The associate editor coordinating the review of this manuscript and approving it for publication\break was F. A. Author.}

\author{Mohamed Saleh\affilmark{1}}

\author{Matthias Kahl\affilmark{2}}

\author{Muhammad Sabir Sultan Nawaz\affilmark{2}}

\author{Peter Haring Bol\'ivar\affilmark{2} (Senior Member, IEEE)}

\author{Andreas Kolb\affilmark{1}}

\affil{Center for Sensor Systems, ZESS, Computer Graphics and Multimedia Systems, University of Siegen, Germany} 
\affil{Center for Sensor Systems, ZESS, High Frequency and Quantum Electronics, University of Siegen, Germany} 

\corresp{CORRESPONDING AUTHOR: Mohamed Saleh (e-mail: \href{mailto:mohamed.saleh@uni-siegen.de}{mohamed.saleh@uni-siegen.de}).}
\authornote{This work was supported by the Deutsche Forschungsgemeinschaft (German Research Foundation, DFG) - Research Unit 5336: KI-FOR Learning to Sense, Sub-Project KO 2960/19-1, project ID 459284860.}

\markboth{Automatic Calibration for mm-Wave MIMO-SAR Imaging via Inverse Simulation}{M. Saleh {\itshape ET AL}}

\begin{abstract}
Millimeter-wave multiple-input multiple-output synthetic aperture radar (MIMO-SAR) systems enable high-resolution non-invasive imaging but require precise system calibration to mitigate hardware-induced phase offsets. Conventional calibration techniques typically rely on a measurement of an idealized scatterer such as a metallic plate as calibration target. The analytical compensation factors applied during calibration require precise prior knowledge of the target's distance, tilt, and scattering behavior, as well as of the transmitters' and receivers' phase centers. These requirements limit reconstruction quality in practice, as such prior knowledge always has limited accuracy. We present an inverse simulation calibration framework that jointly estimates the pose of a calibration target, the system phase offsets, and the phase centers, using a differentiable forward simulation of the target in place of the analytical model. We show that this joint problem is ill-posed unless the system phase is restricted to the form supported by the hardware: the phase contributions of the transmitter and receiver channels add separately. This restriction also allows correcting errors in the assumed pose of the calibration target and in the antenna phase centers, provided that such errors change the round-trip path length in a way that cannot be separated into independent transmitter- and receiver-dependent terms. This condition can be evaluated from the array geometry before any measurement is taken. Experimental validation with a $10\times31$ MIMO-SAR system operating at 235--270~GHz shows that the plate-based auto-calibration improves the focused signal on an extended metallic object by 3.4 dB over a conventional calibration.
\end{abstract}


\maketitle

\section{INTRODUCTION}

Imaging at millimeter-wave and terahertz (THz) frequencies has emerged as a powerful modality for non-invasive sensing, offering sub-millimeter spatial resolution and the ability to penetrate dielectric materials. 
Multiple-input multiple-output synthetic aperture radar (MIMO-SAR) architectures synthesize large virtual apertures by combining broadband measurements from multiple transmitter ($T_x$) – receiver ($R_x$) pairs, whose effective phase centers form a virtual array, with the radar platform’s motion to synthesize a large aperture and produce high-resolution 3D images at a fast imaging rate. For coherent image reconstruction algorithms, such as the back-projection algorithm (BPA), are required, which are highly sensitive to phase data imperfections. Unknown and highly frequency dependent phase offsets arising from cable and waveguide length variations, from local oscillator and component mismatches, and from antenna array misalignments severely degrade image quality, focus and quantitative accuracy, making precise system calibration a mandatory prerequisite for accurate image reconstructions.

Traditional MIMO-SAR calibration protocols typically rely on precise information about the geometric position of the $T_x$ and $R_x$ elements, as well as the accurate localization of well-characterized calibration targets, such as ideal metallic plates, to capture the system response. In these methods, the raw measurement is calibrated using matched/short references, where the phase offset is often compensated by computing an analytical path-length correction factor during reconstruction \cite{Yanik20,Shao23,Duerr21,Alvarez21,Grove23}. This calibration scheme has been widely used in MIMO-SAR radar systems due to its conceptual simplicity and high signal-to-noise ratio. Although effective in controlled environments, this approach suffers from three critical limitations. First, it assumes an ideal specular reflecting calibration target, ignoring, \eg, surface roughness and scattering. Second, it requires precise prior knowledge of the calibration plane's distance and tilt, which introduces systematic errors across the aperture. Third, the compensation term is static; once computed, it cannot be reused with alternative calibration targets without re-deriving analytical expressions.

Recent advances in computational imaging have demonstrated that differentiable forward simulations can replace analytical models by learning system behavior directly from data \cite{saleh2026direct, hofmann2025inverse}. Inverse simulation techniques optimize scene and sensor parameters by minimizing the discrepancy between real measurements and synthetic predictions, enabling reconstruction-free parameter estimation with sub-wavelength precision \cite{saleh2026direct}. In \cite{saleh2026direct}, however, the measurement was still calibrated in a traditional way, \ie, using a reflective plate at a known distance and an estimated tilt of $0$ degrees.

In this paper we use inverse simulation for the calibration of the MIMO-SAR system itself. Rather than relying on analytical compensation factors based on the prior knowledge of the system's and calibration target's geometry, we simulate the electromagnetic response of the calibration target. This data-driven simulation allows us to isolate and extract the hardware-induced starting phases directly from the measured target response. The pose (height and tilt) of the calibration plate is a parameter of this simulation. It is estimated from the same measurement and does not have to be known in advance. Furthermore, because the calibration relies on simulating the measurement process rather than deriving closed-form analytical expressions, the method generalizes seamlessly to arbitrary calibration targets, provided a template CAD model is available.

A key contribution of our approach is to exploit the additive separability of the system phase offsets as a structural constraint for the joint estimation of the calibration target’s pose and the system phase. In our setup, this constraint reduces the number of phase parameters from 19,840 to 2,624. The separability follows from the physical structure of the radar system. Cable lengths, waveguides, local oscillator and amplifier paths (and consequently signal phases) are associated with individual transmitter and receivers, such that, at each frequency, the overall system phase offset can be expressed as the sum of a transmitter-specific and a receiver-specific term. Without this constraint, the joint estimation problem is ill-posed, as an independent phase offset for each transmitter–receiver–frequency combination can compensate for any error in the assumed target pose. Under the separability constraint, however, only separable component of the extracted phase can be attributed to the system's hardware offsets. We exploit this property by estimating the target pose through minimization of the \emph{non-separable component}.

The same constraint decides which calibration targets can be used. A pose error is only detectable if the resulting changes in the phase offset are not separable themselves. We call this the \emph{observability of the pose}. We derive the condition and show how it is evaluated for a given array from the geometry alone, before any measurement is taken.

Finally, optimizing a calibration target's pose has to know the precise locations of the phase centers of the antennas. The effective phase centers of our antennas lie several millimeters behind the geometric plane at which the antennas are mounted. We estimate the transmitter and receiver phase centers once, which improves the reconstruction results for both the conventional calibration and our auto calibration approach.

The main contributions of this work are:
\begin{itemize}
\item An autonomous calibration framework that leverages high-fidelity simulations of the calibration target to accurately estimate unknown phase offsets, replacing error-prone geometric measurements and analytical compensation with robust, simulation-driven phase extraction.
\item Prior-free geometric calibration through optimization of the target's pose, while simultaneously recovering the corresponding system phase offsets, removing the need for precise mechanical alignment or prior knowledge of the reference plane position
\item A target-agnostic auto calibration capability subject to an observability condition on the reference geometry, which we derive and evaluate for point, planar, spherical and multi-target references.
\item Calibration of the effective antenna phase centers from the target reference data as a one-time fit to compensate for the transmitter horn antennas and receiver silicon lenses.
\end{itemize}

\section{Related Work}

\subsection{Calibration with Known Calibration Targets}
Most of the conventional calibration methods require dedicated known calibration targets. They measure the known shape at a known position and compare the response with an analytical model of it. In the far field, \cite{zhao2021calibration} uses three active transponders as point scatterers to compensate amplitude, delay and residual phase errors using least squares and computationally intensive genetic algorithms. In the near field, \cite{he2024calibration} performs a two-step calibration to remove hardware-induced amplitude and phase errors by placing dihedral reflectors and ellipsoidal cylinders and utilizing adaptive channel weighting. Hardware-induced phase discrepancies due to independent phase-locked loops (PLLs) were compensated in \cite{10999737, 9052489} using a calibration reference at known distance. Similarly, electrically large mm-Wave radar calibration in \cite{9784483} employed virtual phase center analysis and signal processing to compensate antenna array geometric errors. Furthermore, \cite{10287943} introduced a movement-based calibration (MBC) method without prior positioning information of corner cube ($16$\,cm sides) and metal cylinder ($15$\,cm radius and $15$\,cm height) placed in far and near field respectively. All of these methods require controlled experimental setups and a known calibration target whose response can be written in closed form, such as a point, a plane or a corner.

\subsection{Image-Based Calibration}
Image-based methods estimate the errors from the reconstructed SAR images. For instance, in \cite{wahl1994phase}, image-based Phase Gradient Autofocus (PGA) algorithm was proposed to increase image quality by removing unknown phase errors from high dynamic range and clutter-suppressed reconstructed SAR scenes. Particle swarm optimization (PSO) algorithm \cite{guo2019imaging} was used to correct image plane parameters to minimize image entropy. Similarly, image entropy optimization was carried out by \cite{11366230} with the aid of PAST, Adamax and Conjugate Gradient algorithms to estimate and refine $T_x$-$R_x$ channel mismatches. These methods need a scene that focuses well and correct only the errors that degrade a focus measure. An error that moves the whole image without blurring it does not change such a measure.

\subsection{Self-Calibration}
Self-calibration techniques estimate unknown errors without requiring external calibration targets or precise prior knowledge about them. \cite{wylie1994joint} presented a least-square based method for joint direction of arrival (DOA) estimation using MUSIC algorithm and phase self-calibration for linear equi-spaced array. Building on the concept of joint optimization, iterative unified sparse recovery-based space time adaptive processing approach was used in \cite{ma2014sparse} to perform clutter suppression and estimate gain and phase errors in antenna array. Direct coupling between array elements was exploited by \cite{9237130, 8510480} to eliminate hardware-induced phase errors. Most recently, in-line with our objective, automatic calibration technique was used in \cite{11410094} to identify ambient radio anchors for phase calibration of commercial mm-Wave 77GHz automotive radars which does not require precise prior knowledge about the calibration targets, but they are considering point scatterers in far field rather than extended targets in near field. \cite{Liu2012SparseSB} estimates the position error of every transmitter and receiver of a MIMO radar together with a sparse image. They assume a narrowband far-field model in which every scatterer is an ideal point in one range-angle cell. They tested their method in simulation only, with five transmitters and five receivers. Most self-calibration methods model the scene as point scatterers in the far field. Our reference instead is an extended object in the near field.

\subsection{Inverse Simulation}
Inverse Simulation replaces the analytical model by a forward simulation of the measurement. \cite{hofmann2025inverse} uses a differentiable simulation of a near-field MIMO radar to estimate material parameters, with the scene geometry supplied by depth cameras. \cite{saleh2026direct} estimates the position and size of objects directly from raw MIMO-SAR data at 235-270 GHz, but calibrates the measurement beforehand with a plate at a known distance. None of these methods calibrates a near-field wideband MIMO-SAR system with an extended reference whose response is simulated and whose pose is unknown. This is the gap we address.

\section{MIMO-SAR Imaging}
\label{s:mimosar}

In MIMO-SAR, the imaging system consists of a set of transmitters
$\cT=\{\bp t_n\}_{n=1}^{n_T}$ and receivers
$\cR=\{\bp r_l\}_{l=1}^{n_R}$, where $\bp t_n,\bp r_l\in\mathbb{R}^3$ denote their spatial positions. For each transmitter-receiver pair, measurements are acquired at a set of frequencies
$\cF=\{f_m\}_{m=1}^{n_F}$, yielding the complete measurement set
\[
\bp M=\left(m(\bp t,\bp r,f)\right)_{\bp t\in\cT,\bp r\in\cR,f\in\cF},
\]
which, for now, is assumed to not contain any system-induced phase offsets.

To reconstruct a three-dimensional image, the imaging volume is discretized into a regular grid of points
$\bp g=(x,y,z)^\top$, each representing a hypothetical point reflector. Image reconstruction is performed using a matched-filter back-projection algorithm (BPA)~\cite{ahmed2021microwave}. For every grid point $\bp g$, the measured signals are phase-corrected according to the propagation distance from transmitter (abbreviated $T_x$) $\bp t_n$ to $\bp g$ and from $\bp g$ to receiver  (abbreviated $R_x$) $\bp r_l$. The complex-valued matched filter correlation at grid point $\bp g$ is then computed as
\begin{equation}
R(\bp g)=
\sum_{f\in\cF}
\sum_{\bp t\in\cT}
\sum_{\bp r\in\cR}
m(\bp t,\bp r,f)
\,
\cdot
\overline{
e^{-j\frac{2\pi f}{c_0}
\left(
d(\bp t,\bp g)+d(\bp g,\bp r)
\right)}},
\label{eq:cross-correlation}
\end{equation}
where $d(\bp p,\bp q)$ denotes the Euclidean distances between any spatial points $\bp p$ and $\bp q$, and $c_0$ is the speed of light in vacuum.

\section{METHOD}
\label{s:method}

\subsection{Phase Calibration}
\label{s:method.phase_correction}

\begin{figure}[ht]
    \centering
    \includegraphics[width=0.8\linewidth]{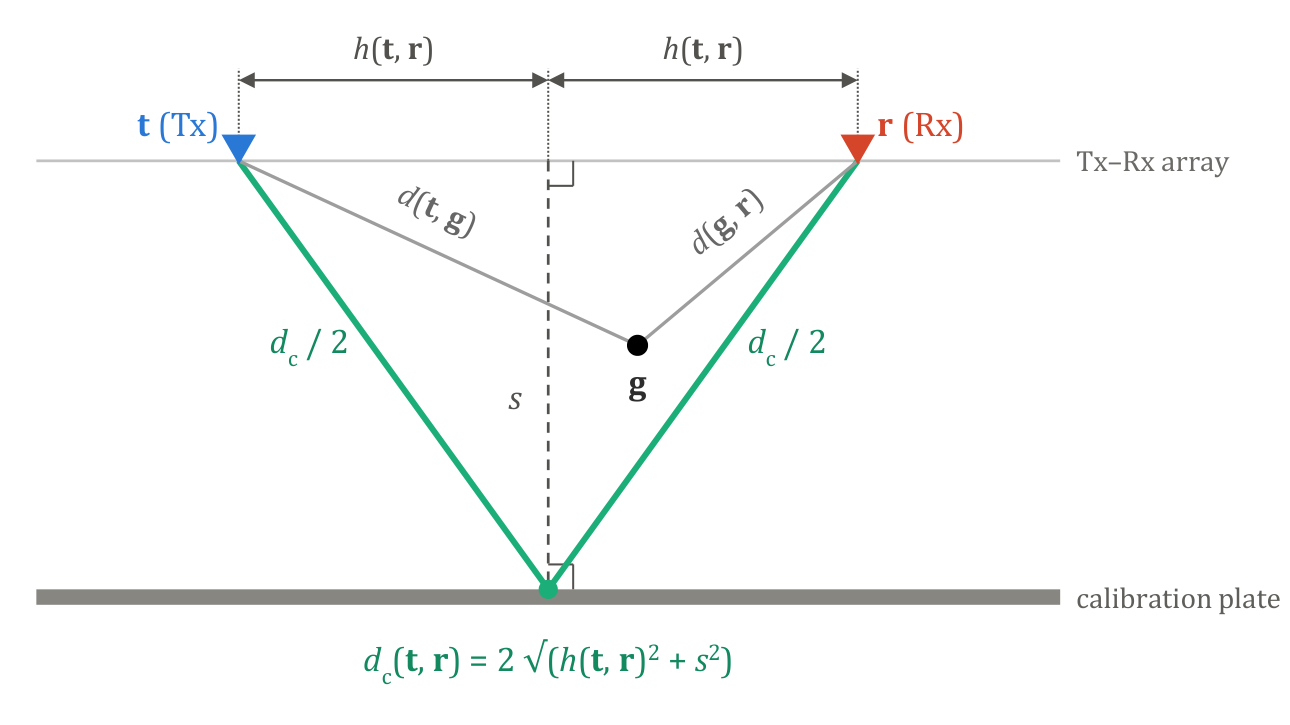}
    \caption{Compensation term for reconstructing calibrated measurements.}
    \label{fig:cal_reconstruction}
\end{figure}

In conventional MIMO-SAR imaging, the unknown system phase offsets introduced by the hardware are compensated during image reconstruction by incorporating an analytical path-length correction into the propagation model. This formulation is well suited for image reconstruction, since it removes the phase errors without explicitly estimating the underlying system phases. However, our auto-calibration approach requires direct access to these unknown phase offsets. We therefore reformulate the conventional compensation such that the system-induced phases become explicit while remaining mathematically equivalent to the original reconstruction.

In any case, two calibration measurements are taken. In the first measurement $\bp M_{\text{short}}$, the maximum reflection at a specific distance is measured using an ideal reflector parallel to the $T_x$ and $R_x$ arrays. 
Note that this calibration approach requires a very accurate alignment and physical measurement of the spatial pose of the calibration target, \ie, a calibration plane that is (nearly) perfectly parallel to the $T_x$-$R_x$-plane at a known distance $s$; see Fig.~\ref{fig:cal_reconstruction}.
In a second measurement $\bp M_{\text{match}}$, the signals from the transmitters are deflected into free space by the reflector so that the measured signals at the receivers ideally only contain system noise and crosstalk. These measurements are used to correct the raw measurements $\bp M_{\text{raw}}$ of the real scene to get the phase corrected measurement $\bp M_{\text{corr}}$ as follows:
\begin{equation}
\bp M_{\text{corr}} = \frac{\bp M_{\text{raw}} - \bp M_{\text{match}}}{e^{j\arg(\bp M_{\text{short}} - \bp M_{\text{match}})}},
\label{eq:calibration}
\end{equation}
where $\arg(c)$ extracts the phase of a complex value $c$. 

In order to compensate for the calibration process during the reconstruction, an analytical path-length correction factor $\bp d_c$ is subtracted from the total propagation path in (\ref{eq:cross-correlation}):

\begin{align}
R(\bp g) &= \sum_{f\in\cF} \sum_{\bp t\in\cT} \sum_{\bp r\in\cR} m_{\text{corr}}(\bp t, \bp r, f) \cdot \label{eq:reconst_compensation_traditional}\\ \notag
    &\qquad\qquad\qquad\qquad\overline{e^{-j \frac{2 \pi f}{c_0}(d(\bp t, \bp g)+d(\bp g, \bp r)-d_c(\bp t, \bp r))}},
\notag \\
&= \sum_{f\in\cF} \sum_{\bp t\in\cT} \sum_{\bp r\in\cR} \left(m_{\text{corr}}(\bp t, \bp r, f)\cdot e^{-j\frac{2 \pi f}{c_0}(d_c(\bp t, \bp r))}\right) \cdot \notag \\
    &\qquad\qquad\qquad\qquad\overline{e^{-j\frac{2 \pi f}{c_0}(d(\bp t, \bp g)+d(\bp g, \bp r))}},
    \label{eq:reconst_compensation_reformulated}
\end{align}
where $d_c(\bp t, \bp r) = 2 \sqrt{h(\bp t, \bp r)^2 + s^2}$ is the distance traveled from the transmitter $\bp t$ to the calibration plane and back to the receiver $\bp r$ (under perfect reflection assumption), $h(\bp t, \bp r)$ is the half distance between $\bp t$ and $\bp r$ and $s$ is the known short distance from the $T_x$-$R_x$ array to the calibration plane as shown in Fig.~\ref{fig:cal_reconstruction}.

Based on this formulation, the unknown system phase can be isolated, as deduced in the following. Considering all $T_x$-$R_x$ pairs, the vector of the analytical propagation distances $\bp d_c = \left( d_c(\bp t, \bp r) \right)_{\bp t \in \mathcal{T}, \bp r \in \mathcal{R}}$ is used to construct the ideal phase response.
Given the vector of the analytical propagation distances $\bp d_c$, the frequency-dependent calibrating plane measurement $\bp M^\phi_{\text{prop}}(f)$ (w/o system phase offset)  can be calculated for each $T_x$-$R_x$ pair ($\bp t, \bp r$) to form the perfect, ideal phase measurement

\begin{equation}
\bp M^\phi_{\text{prop}}(f) = e^{-j \frac{2 \pi f}{c_0}(\bp d_c)}.
\label{eq:dc_measurement}
\end{equation}

Dividing the measured data by the simulated term \eqref{eq:dc_measurement} isolates the intrinsic system starting phases, as the geometric propagation distance to the reference plane cancels out analytically. The unknown system phases can then be approximated by
\begin{equation}
\bp M^\phi_{\text{sys}} = \frac{e^{j\arg(\bp M_{\text{short}}-\bp M_{\text{match}})}}{\bp M^\phi_{\text{prop}}} = \frac{e^{-j\frac{2 \pi f}{c_0}(\bp d_c^*)} \cdot e^{-j\pmb{\phi}_s}}{e^{-j\frac{2 \pi f}{c_0}(\bp d_c)}} \approx e^{-j\tilde{\pmb{\phi}_s}}
\label{eq:phase_extraction}
\end{equation}
where $\pmb{\phi}_s = \left( \phi_s(t, r, f) \right)_{t \in \mathcal{T}, r \in \mathcal{R}, f \in \mathcal{F}}$ is the unknown starting phase of the system, $\bp d_c^* = \left( d_c^*(\bp t, \bp r) \right)$ is the accurately measured propagation distance of the radiation from the transmitter $\bp t$ to the plane and back to the receiver $\bp r$ and $\tilde{\pmb{\phi}_s}$ is the estimated starting phase extracted from the measurement.

These phases are subsequently removed from the target raw measurement $\bp M_{\text{raw}}$, eliminating the analytical compensation term during reconstruction (\ref{eq:reconst_compensation_traditional}), which further simplifies it back to (\ref{eq:cross-correlation}). The phase corrected measurement $\bp M_{\text{corr}}$ for any raw measurement $\bp M_{\text{raw}}$ is given as:
\begin{equation}
\bp M_{\text{corr}} = \frac{\bp M_{\text{raw}}-\bp M_{\text{match}}}{\bp M^\phi_{\text{sys}}} = \frac{e^{-j\frac{2 \pi f}{c_0}(\bp d_{\text{obj}})} \cdot e^{-j\pmb{\phi}_s}}{e^{-j\tilde{\pmb{\phi}_s}}} \approx e^{-j\frac{2 \pi f}{c_0}(\bp d_{\text{obj}})}
\label{eq:phase_removal}
\end{equation}
where $\bp d_{\text{obj}} = \left( d_{\text{obj}}(\bp t,\bp r) \right)_{\bp t \in \mathcal{T}, \bp r \in \mathcal{R}}$ is the measured propagation distance of the radiation from the transmitter $\bp t$ to the scanned object and back to the receiver $\bp r$ (without $T_x$ and $R_x$ phase offsets).

\begin{figure*}[ht]
    \centering
     \begin{subfigure}[b]{0.3\textwidth}
         \centering
         \includegraphics[width=\textwidth]{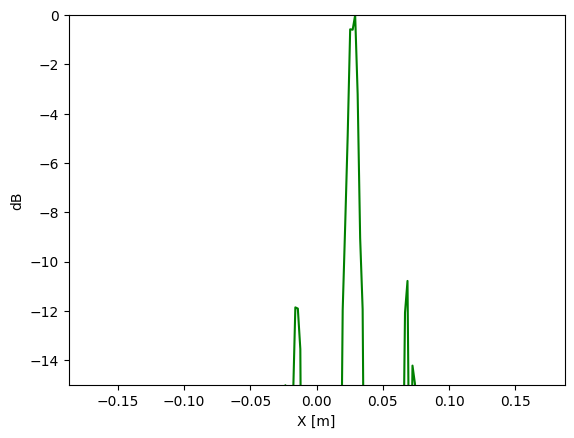}
         \caption{Traditional (\ref{eq:reconst_compensation_traditional})}
     \end{subfigure}
     \hfill
     \begin{subfigure}[b]{0.3\textwidth}
         \centering
         \includegraphics[width=\textwidth]{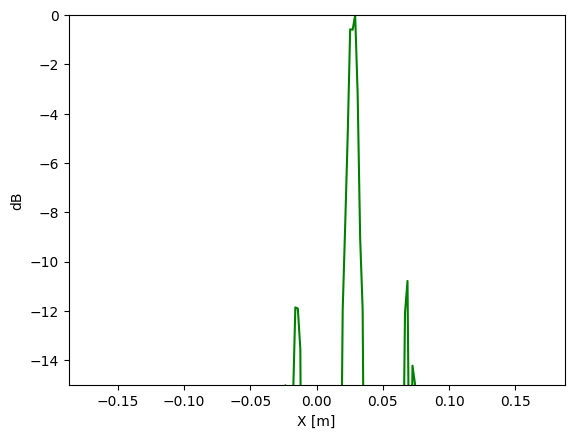}
         \caption{Analyt. reform. (\ref{eq:reconst_compensation_reformulated})}
     \end{subfigure}
     \hfill
     \begin{subfigure}[b]{0.3\textwidth}
         \centering
         \includegraphics[width=\textwidth]{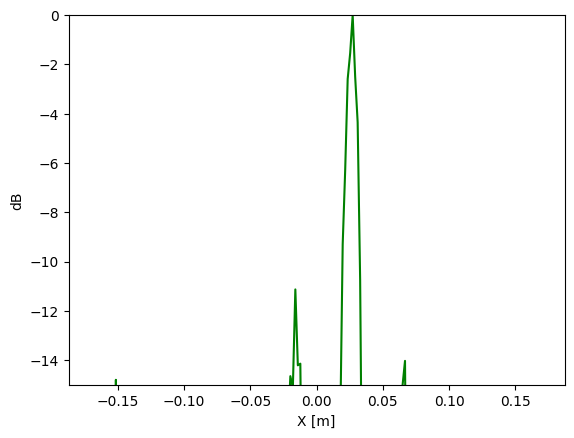}
         \caption{Simulation using (\ref{eq:reconst_compensation_reformulated})}
     \end{subfigure}\\
     \caption{Comparison of the reconstruction of the measurement of a sphere using the traditional approach (left), the reformulated approach with the analytic estimation of $\bp d_c$ (center), and using a simulation of the calibration plane (right) at 15~dB.}
     \label{fig:reformulation_effects}
\end{figure*}

This formulation allows further improvement by replacing the analytical path-propagation $\bp d_c$, which, so far, only accounts for perfect specular reflections, with a more accurate simulation of a scene comprising the calibration plate using the simulator presented in~\cite{saleh2026direct}. This replacement already improves the reconstruction accuracy as shown in Fig.~\ref{fig:reformulation_effects}. 

Furthermore, this formulation naturally generalizes to arbitrary calibration objects where analytic path propagation is hard to compute. By replacing the simulated plane with a different target and following an identical measurement-to-extraction pipeline, the system phases can be robustly characterized regardless of target shape. Sec.~\ref{s:results}-\ref{s:results.bpa_recons} shows the effects of different calibration targets.

\subsection{Degrees of Freedom of the Extracted Phase}
\label{s:method.dof}

The estimate $\bp M^\phi_{\text{sys}}$ obtained from (\ref{eq:phase_extraction}) comprises one independent real phase offset per transmitter-receiver-frequency triple, \ie, $n_T\cdot n_R\cdot n_F$ unknowns, which is exactly the number of complex observations in a single acquisition. An unconstrained estimator of this size reproduces the calibration measurement perfectly for any assumed target pose $\xi$, \ie, any pose error can be represented with or compensated by $\bp M^\phi_{\text{sys}}$ w/o a residual.

The physical sources of the offset, \eg, cable lengths and local-oscillator (LO) paths, are properties of an individual transmitter or receiver and do not depend on the transmitter-receiver \emph{combination}. The true system phase is therefore separable,
\begin{equation}
    {\phi}_s(t, r, f) = a_t(f) + b_r(f),
\label{eq:separable_phase}
\end{equation}
where $a_t(f)$ and $b_r(f)$ are the phase offsets of transmitter $t$ and receiver $r$ for frequency $f$, respectively. This reduces the unknowns from $n_T\cdot n_R\cdot n_F = 19,840$ to $(n_T + n_R)n_F = 2,624$ for the system considered here (a factor of 7.6). Moving from phase values to unit complex numbers, we get $e^{-j\phi_s(t, r, f)} = A_t(f) B_r(f)$, with $A$ and $B$ unit modulus complex numbers.

A stricter physical parametrisation ${\phi}_s(t, r, f) = \alpha_t + \alpha_r + 2 \pi\cdot f\cdot (\tau_t + \tau_r)$ with constant offsets $\alpha$ and channel delays $\tau$ would use only $2(n_T + n_R) = 82$ parameters. However, we use the weaker form of (\ref{eq:separable_phase}) as it requires no phase unwrapping, and, as shown in Sec.~\ref{s:method}-\ref{s:method.observability}, it is the separability in $(\bp t, \bp r)$ that determines the observability of the pose.

\subsection{Inverse Simulation Framework}
\label{s:method.inverse}

Saleh\etal\cite{saleh2026direct} proposed a reconstruction-free framework for the direct estimation of scene or object parameters in MIMO-SAR systems using a differentiable forward simulator. Here, we mainly focus on specific aspects related to applying the approach to the calibration task at hand. Starting from a parameterized scene, the forward simulator synthesizes raw MIMO-SAR measurements, which are compared to the measured data by a differentiable loss function $\mathcal{L}$. The resulting gradients are propagated back through the forward simulator to iteratively update the scene parameters $\beta$.

The forward simulation synthesizes the expected raw MIMO-SAR measurements by tracing propagation paths $\bp x$ from each transmitter to every receiver through the parameterized scene. Each path $\bp x$ from the set of all simulated paths $\mathcal{X}$ is assigned an amplitude according to the antenna characteristics, propagation distances, and surface interactions with the scene, while its phase is determined by the accumulated propagation distance. The contributions of all sampled paths are then coherently accumulated for every transmitter-receiver-frequency combination to obtain the simulated raw measurements.

The received power associated with an individual propagation path $\bp x$ from transmitter $\bp t$ to receiver $\bp r$ is given by
\begin{equation}\label{eq:sim-amplitude}
    P_r(\bp x) = A_e \cdot \frac{I(\bp x)}{d_r^2} 
\end{equation}
where $I(\bp x)$ denotes the radiant intensity scattered towards the receiver $\bp r$ along path $\bp x$, $d_r$ is the distance from the last interaction point on the object to $\bp r$, and $A_e$ is the effective aperture of the receiving antenna. 

Given transmitter $\bp t\in\cT$, receiver $\bp r\in\cR$, and frequency $f\in\cF$, the signal $S_{\bp r\rightarrow\bp t;f}$ received at the receiver $\bp r$ can be written in discretized form as:
\begin{equation}\label{eq:signal-eq}
    S_{\bp r\rightarrow\bp t;f} = \frac1{|\mathcal{X}|}\sum_{\bp x \in\mathcal{X}} A_{\bp x} e^{-j\frac{2 \pi f}{c_0}(d_{\bp x})},
\end{equation}
where $d_{\bp x}$ is the distance traveled by the path $\bp x$ and $A_{\bp x}$ is the amplitude of the path which is given as $A_{\bp x} \approx \sqrt{P_r(\bp x)}$.

Conceptually, the overall goal is to estimate scene parameters $\beta$ given the real measurement $\bp S^{\text{real}}_{\cT\rightarrow \cR; \cF}$ that comprises all transmitter-receiver-frequency measurements, such that $\beta\approx\beta^{\text{real}}$, where $\beta^{\text{real}}$ are the real, but unknown scene parameters.
The differentiable forward simulator described above can be used as inverse simulation framework that solves the parameter estimation task. It treats the underlying non-linear optimization problem, by minimizing a tailored objective function $\mathcal{L}$ that measures the discrepancy between the simulated and actual raw measurement data, $\bp S^{\text{real}}_{\cT\rightarrow \cR; \cF}$ and $\bp S^{\text{sim}}_{\cT\rightarrow \cR; \cF}$, respectively. The iterative gradient optimization improves the scene parameters $\beta$ until the simulated signals align with the observed data, yielding the final scene parameter estimate $\beta^*$.
\begin{equation} \label{eq:4}
\beta^* = \underset{\beta}{\text{argmin}} \quad \mathcal{L}(\bp S^{\text{sim}}_{\cT\rightarrow \cR; \cF}(\beta), \bp S^{\text{real}}_{\cT\rightarrow \cR; \cF}(\beta^{\text{real}})).
\end{equation}
For further details, we refer the reader to \cite{saleh2026direct}.

\subsection{Optimization of Calibration Target}

\begin{figure*}[ht]
    \centering
    \includegraphics[width=1.0\linewidth]{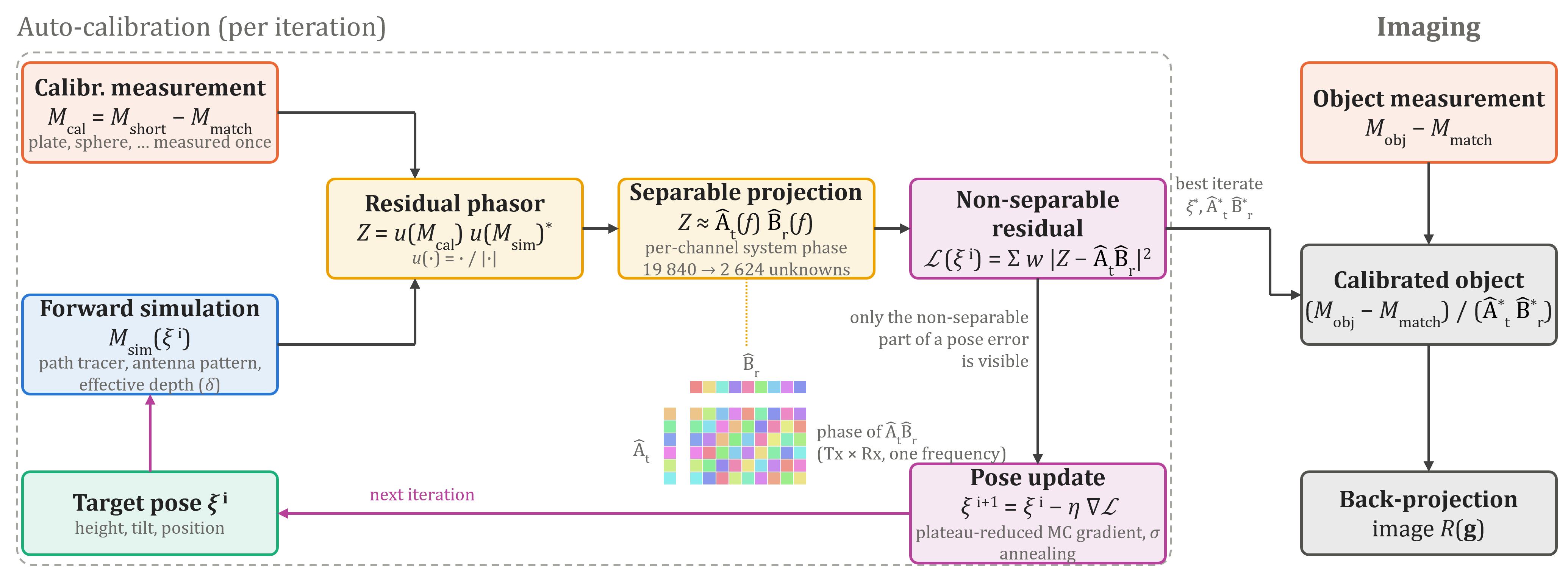}
    \caption{Schematic description of the phase correction using the inverse simulation framework.}
    \label{fig:cal_diagram}
\end{figure*}

The inverse simulation framework introduced in Sec.~\ref{s:method}-\ref{s:method.inverse} estimates unknown scene parameters by iteratively matching simulated and measured raw MIMO-SAR signals. We transfer this idea to system calibration by treating the pose $\xi$ of the calibration target as the generic unknown scene parameter $\beta$. Fig.~\ref{fig:cal_diagram} depicts an overview of our approach.

In contrast to purely estimating scene parameters, the simulated measurement serves a second purpose, \ie, to extract the hardware-induced system phase offsets $\pmb{\phi}_s$ according to (\ref{eq:phase_extraction}). The non-separable residual of those phase offsets guides the optimization towards the target pose, as described in Sec.~\ref{s:method}-\ref{s:method.objective}. Consequently, every optimization step simultaneously refines the estimated target pose and the corresponding phase correction.

Starting from a current estimate of the calibration target pose $\xi^i$, the forward simulator generates the corresponding measurement $\bp M_{\text{sim}}(\xi^i)$ according to (\ref{eq:signal-eq}). Note that this quantity, as well as all derived ones, depends on the current calibration target pose $\xi^i$.
The measured calibration data $\bp M_{\text{short}}$ is compared with the simulated measurement $\bp M_{\text{sim}}(\xi^i)$ using the observable non-separable loss of the estimated phase (as described below in Sec.~\ref{s:method}-\ref{s:method.objective}). The resulting gradients are back-propagated through the differentiable forward simulator to update the pose parameters, yielding $\xi^{i+1}$. As the estimated pose approaches the true target geometry, the extracted system phases become increasingly accurate, leading to progressively improved phase correction.

\subsection{Objective Function}
\label{s:method.objective}
\begin{figure}[ht]
    \centering
    \includegraphics[width=\linewidth]{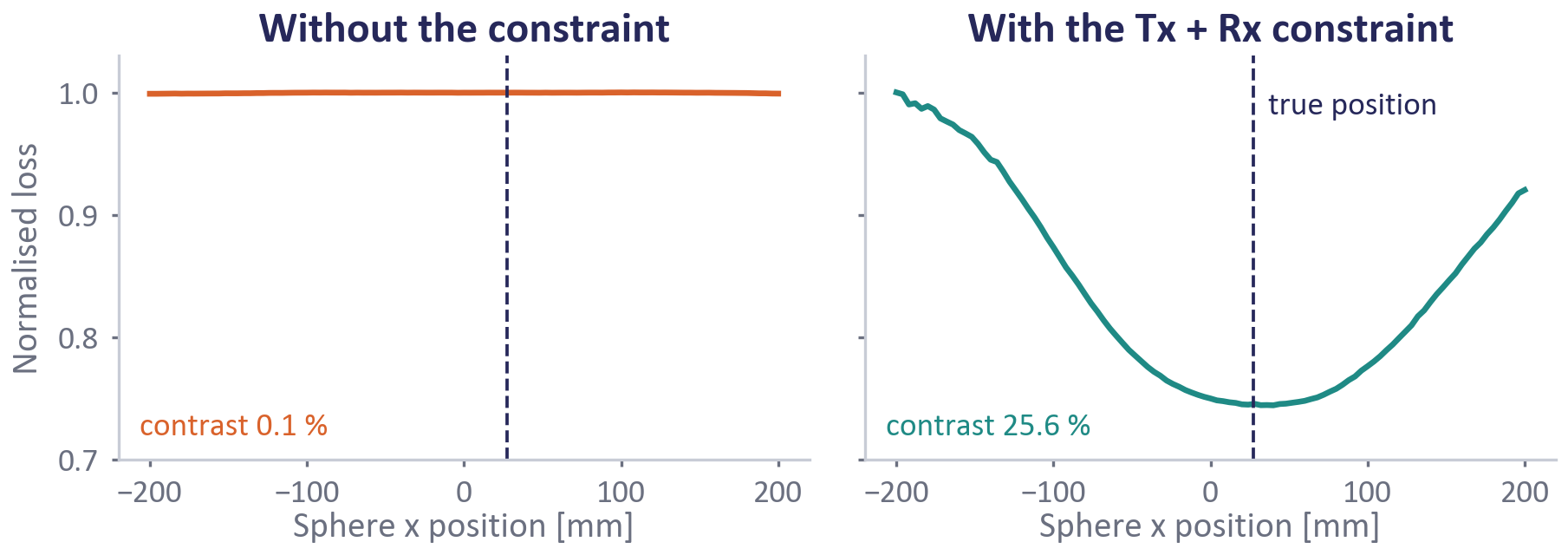}
    \caption{Loss landscape comparison: The left side uses a self-referencing loss comparing the phase corrected measurement with $\bp M_{\text{sim}}$ using the loss from \cite{saleh2026direct}. The right handside shows our newly derived loss described in this Sec.~\ref{s:method}-\ref{s:method.objective}.}
    \label{fig:loss_landscape_comparison}
\end{figure}

As we discussed in Sec.~\ref{s:method}-\ref{s:method.dof}, an unconstrained estimator of $\pmb{\phi}_s$ can compensate any pose error introduced by changing the simulated calibration target pose $\xi$. Consequently, any objective function designed to estimate $\pmb{\phi}_s$, thus correcting the measured calibration data $\bp M_{\text{short}}$  and comparing the result against $\bp M_{\text{sim}}(\xi)$ yields a constant loss landscape, making the joint optimization of pose $\xi$ of the calibration target and system phase offsets $\pmb{\phi}_s$ ill-posed (see Fig.~\ref{fig:loss_landscape_comparison}).

Let 
\begin{equation}
    Z(t,r,f;\xi) = \frac{\bp M_{\text{short}} - \bp M_{\text{match}}}{\lvert \bp M_{\text{short}} - \bp M_{\text{match}}\rvert} \cdot \overline{\left(\frac{\bp M_{\text{sim}}(\xi)}{\lvert \bp M_{\text{sim}}(\xi)\rvert}\right)}
    \label{eq:phaseoffset-full}
\end{equation}
denote the residual phase at the trial pose $\xi$, \ie, the system phase $\pmb{\phi}_s$ that would be assumed if $\xi$ was correct (\ref{eq:phase_extraction}). Rather than correcting the measurement with $Z$ and comparing against the simulation, we compare $Z$ against the \emph{separable phase offset model} of (\ref{eq:separable_phase}) and compute the residual that the model cannot compensate:
\begin{equation}
    \mathcal{L}(\xi) = \sum_{t,r,f} w_{trf} \bigl\lvert\, Z(t,r,f;\xi) \;-\; A_t(f)\,B_r(f) \,\bigr\rvert^{2}
\label{eq:loss}
\end{equation}
where $A_t(f)$ and $B_r(f)$ are unit-modulus phasors chosen to minimize the sum. 

To prevent a corruption of the estimation of $A_t(f)$ and $B_r(f)$ by low-amplitude components with random phase, we introduce weights $w_{trf} \propto \lvert \bp M_{\text{short}}\rvert\,\lvert \bp M_{\text{sim}}(\xi)\rvert$ that are normalized to the overall peak value and are clamped to $0$ for 20 dB below the peak.

Conceptually, a pose error can still be compensated by the calibration using \eqref{eq:loss}, but only to the extent that the geometric phase it produces is itself separable in (t, r); we will discuss this in detail in Sec.~\ref{s:method}-\ref{s:method.observability}.

For each frequency $f$, (\ref{eq:loss}) is a phase-only rank-one factorisation of the unit modulus matrix $Z_f \in \mathbb{C}^{n_T \times n_R}$, solved by weighted alternating least squares:
\begin{equation}
  A_t \leftarrow \angle \sum_{r} w_{tr} Z_{tr}\overline{B_r},
  \qquad
  B_r \leftarrow \angle \sum_{t} w_{tr} \overline{A_t} Z_{tr}.
  \label{eq:separable_extraction}
\end{equation}
We initialize $B_r$ from the column-wise mean of $Z_f$ and iterate until convergence ($\approx 30$ iterations).

\subsection{Non-Separability as Observability Criteria}
\label{s:method.observability}

For phasors $A_t(f) = e^{-ja_t(f)}$ and $B_r(f) = e^{-jb_r(f)}$, the term $A_t(f) B_r(f)$ in (\ref{eq:loss}) is equivalent to the addition of the phases $a_t(f) + b_r(f)$. 

Since the calibration compensates any phase of the form $a_t(f) + b_r(f)$, a pose error is observable if and only if the phase change it produces is not of that form. For a fixed frequency, let
\begin{equation}
  \psi(t, r) := \psi(t, r,\xi) = \frac{\partial \phi(t, r;\xi)}{\partial \xi}
\end{equation}
be the phase change per unit pose error, where $t$ and $r$ are the antenna positions along the transmitter and receiver rows.

Assume first that $t$ and $r$ vary continuously over the aperture. If $\psi(t, r)$ is separable with respect to $t$ and $r$, \ie, $\psi = g(t) + h(r)$, then
\begin{equation*}
  \frac{\partial \psi}{\partial r} = h'(r),
  \qquad
  \frac{\partial^2 \psi}{\partial t\,\partial r} = 0 .
\end{equation*}
Conversely, a function whose mixed derivative vanishes everywhere on the aperture is of the form $g(t) + h(r)$. In this case, the phase offset estimation compensates a pose error completely if and only if this mixed derivative vanishes identically. Consequently, for  a reference target a residual according to \eqref{eq:loss} can only be detected if
\begin{equation}
  \frac{\partial^2}{\partial t\partial r}\,
  \frac{\partial \phi}{\partial \xi} \not\equiv 0
  \label{eq:observability_condition}
\end{equation}

\textit{Discretized Form.} The loss of (\ref{eq:loss}) does not see $\psi$ on the whole aperture, only its values at the $n_T \times n_R$ antenna positions. For two transmitters $t, t'$ and two receivers $r, r'$ we define the closure
\begin{equation}
  c_{tt'rr'} = \psi(t,r) - \psi(t,r') - \psi(t',r) + \psi(t',r')
\label{eq:closure}
\end{equation}
In case $\psi$ is separable, \ie, $\psi(t, r)=g(t)+h(r)$, that is pose estimation and phase offset extraction compensate each other, all closures vanish, as they represent the integral of the mixed derivative over the rectangle spanned by the four antennas:
\begin{equation}
  c_{tt'rr'} = \int_{t'}^{t}\int_{r'}^{r} \frac{\partial^2 \psi}{\partial t\,\partial r} dr dt
\label{eq:disc_to_cont}
\end{equation}
See Appendix~\ref{app:A} for details.

Note that while for vanishing mixed derivative all closures are zero and the calibration target is not observable under unknown phase offsets, the observability condition \eqref{eq:observability_condition} is necessary but not sufficient for a given transmitter-receiver array and calibration target to be observable.

Based on the observability criterion, it can be shown that an ideal point scatterer as well as two distinct point scatterers that contribute equal amplitudes, are not observable. Two distinct point scatterers that contribute different amplitudes, a plate, and a sphere are observable and can serve as a calibration target (see Appendix~\ref{app:B} for further details). 

So far, we discussed the mixed derivative, which explains why a target works and rules out targets for every transmitter-receiver array as such. However, for utilizing the concept in practice, we need a quantifiable measure of the observability, as discussed below.

Two-way analysis of variance (ANOVA) is a standard statistical tool used to examine the effect of two independent variables (often called factors) on one continuous dependent variable. It splits the measurement matrix into an overall mean, a main effect for each factor and an interaction, which allows us to define a quantitative measure of the observability under specific geometric conditions of a given transmitter-receiver array. 

For a single specular path from transmitter $t$ to receiver $r$, a pose error $\Delta\xi$ changes the phase by $\frac{2\pi f}{c_0}\Delta D(t,r)$, where $\Delta D$ is the change of the path-length matrix at the antenna positions. Whether this change can be observed by a full set of transmitters $\mathcal{T}$ and receivers $\mathcal{R}$ is decided by its interaction,
\begin{equation}
    I(t,r) = \Delta D(t,r) - \overline{\Delta D}(t) - \overline{\Delta D}(r) + \overline{\Delta D},
    \label{eq:interaction}
\end{equation}
where $\overline{\Delta D}(t)$, $\overline{\Delta D}(r)$ and $\overline{\Delta D}$ are the row, column and grand means. $I(t,r)$ is the average of the closures of (\ref{eq:closure}) over all $t'$ and $r'$. It vanishes if and only if $\Delta D = g(t) + h(r)$ on the array: If $\Delta D = g(t) + h(r)$, substituting the means gives $I \equiv 0$. Conversely, if $I \equiv 0$ then $\Delta D = \overline{\Delta D}(t) + \overline{\Delta D}(r) - \overline{\Delta D}$, which is a separable form. Equation (\ref{eq:interaction}) is therefore the exact form of the observability condition for the sampled array, and (\ref{eq:observability_condition}) is its continuous counterpart.

We quantify a reference target by the RMS observable phase that a pose error produces:
\begin{equation}
    \phi_{\text{obs}} = \frac{2 \pi f_c}{c_0} \sqrt{\bigl\langle I(t, r)^2\bigr\rangle}
\label{eq:obsv_phase}
\end{equation}

In Sec.~\ref{s:results}-\ref{s:results.identifiability}, we obtain the observable phases of our candidate calibration targets.

\section{Results}
\label{s:results}

\begin{figure}[ht]
    \centering
    \includegraphics[width=0.9\linewidth]{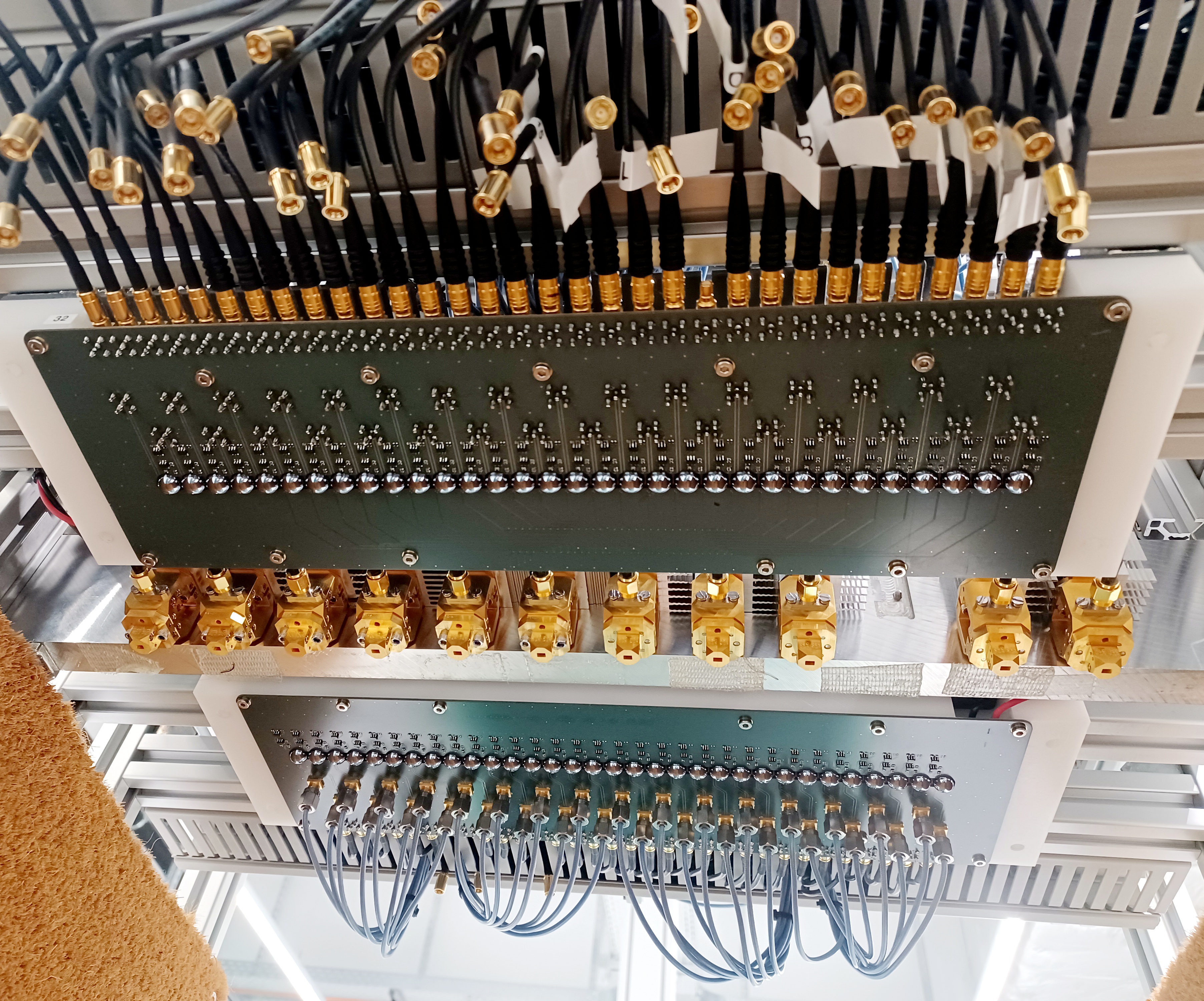}
    \caption{MIMO-SAR hardware, illustrating the 11 $T_x$ array of hollow-waveguide horn antennas (center) and the two green PCB boards with 32 $R_x$ arrays (top and bottom), with the silicon lens coupled $R_x$ elements.}
    \label{fig:hardware}
\end{figure}
\subsection{THz MIMO-SAR System}
\label{s:results.system}
The measurements were acquired using our three-dimensional imaging system, which has been previously described in \cite{saleh2026direct}, \cite{9895822} and \cite{kahl2023sige}. For completeness, the system’s principal hardware characteristics are summarized here.
The system operating over 235–270 GHz uses a hybrid imaging architecture to reduce hardware complexity: synthetic aperture radar (SAR) is performed along the conveyor-belt direction, while multiple-input multiple-output (MIMO) measurements are acquired across that direction. The system comprises linearly polarized, sparse transmitter and receiver antenna arrays (Fig.~\ref{fig:hardware}).

The system operates in reflection mode using a stepped-frequency continuous-wave (SFCW) waveform. The sample under test is placed on the motorized conveyor belt, which moves it along one axis at a nominal distance of 40 cm from the $T_x$ and $R_x$ arrays. The MIMO antenna arrangement comprises 12 $T_x$ elements positioned centrally and 64 $R_x$  elements distributed along the lateral sides of the array. The  $R_x$ elements are mounted on two high-frequency printed circuit boards (PCBs), each carrying 32 elements.

The $T_x$ modules use hollow-waveguide technology with horn antennas and provide a radiated power of 16 dBm. The $R_x$ components are implemented in IHP SG13G2 BiCMOS technology and incorporate bow-tie on-chip antennas with a full width at half maximum (FWHM) of \(20^\circ\). Hyperhemispherical silicon lenses, 4.7 mm in height and 8.8 mm in diameter, are bonded to the receiver chips using adhesive layers assumed to be 10 µm thick. The two receiver groups are oriented at \(-45^\circ\) and \(+45^\circ\), respectively, relative to the transmitters, enabling polarization-resolved measurements.

The $T_x$ and $R_x$ circuitry are driven by separate local oscillators (LOs). On the $T_x$ side, an LO signal spanning 14.69–16.88 GHz is supplied to a high-frequency switching matrix, which selects and drives the 12 $T_x$ elements. The signal is then multiplied by a factor of 16 to reach the millimeter-wave band before radiation by the $T_x$ antennas. On the $R_x$ side, an LO with a fixed frequency offset is used as the reference for down-converting the signals received from reflections from the sample to intermediate frequency (IF). The resulting IF signals from both receiver groups are digitized synchronously and sent to the GPU for image reconstruction  or used as raw MIMO-SAR data for further analysis. A subset of 10 transmitters and 31 receivers is used in this work; see \cite{saleh2026direct} for details.

\subsection{Effective Phase Center}
\label{s:results.phasecenters}

\begin{figure}[ht]
    \centering
    \includegraphics[width=1.1\linewidth]{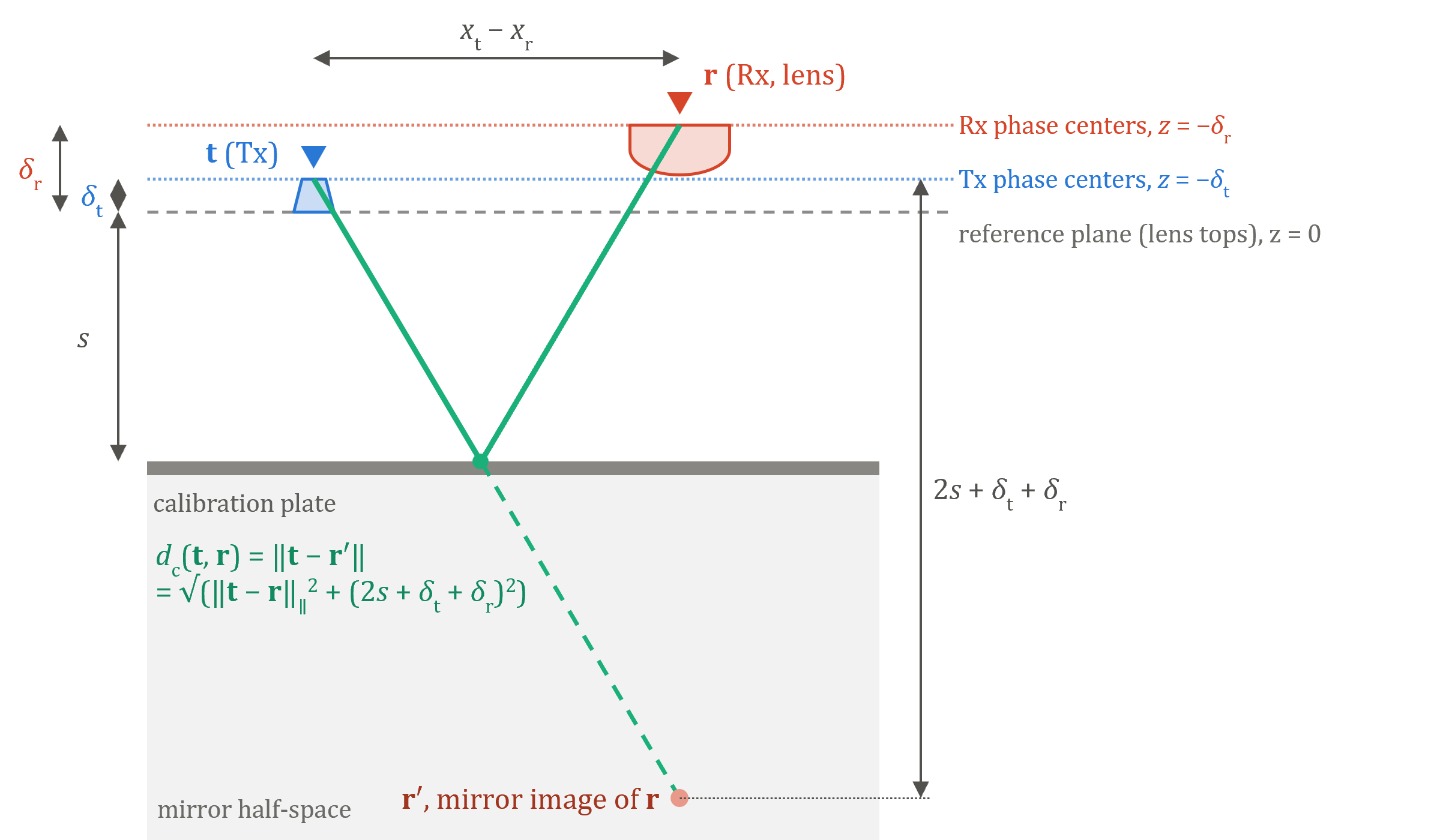}
    \caption{Plate path with the effective phase centers of the transmitters and receivers at height $\delta_t$ and $\delta_r$, respectively, behind the reference plane (lens tops).}
    \label{fig:cal_reconstruction_depth}
\end{figure}

We first demonstrate how our novel calibration concept can be used to accurately estimate the phase center heights of the transmitter and receiver arrays. In Sec.~\ref{s:method}-\ref{s:method.observability}, we show that the observability of calibration object pose variations depends on the non-separability of the path length from the transmitter via the object to the receiver. Likewise, the observability of the variation of the phase center heights in the transmitter and receiver arrays depends on the non-separability of the path length variation induced by their motion.

\emph{Plate.} The analytical calibration plate path $d_c(\bp t, \bp r) = 2 \sqrt{h(\bp t, \bp r)^2 + s^2}$ of Sec.~\ref{s:method}-\ref{s:method.phase_correction} (Fig.~\ref{fig:cal_reconstruction}) assumes that all antennas lie on a common plane, that is the plane from which the calibration plate distance $s$ is measured. However, our system's transmitters radiate from horn antennas and silicon lenses are attached to the receivers, so their effective phase centers lie above that plane at height $\delta_t$ for the transmitters and $\delta_r$ for the receivers (Fig.~\ref{fig:cal_reconstruction_depth}). The round trip is then the distance from transmitter $\bp t$ to the mirror image $\bp r'$ of receiver $\bp r$,
\begin{equation}
    d_c(\bp t, \bp r) = \bigl\lVert \bp t - \bp r' \bigr\rVert = \sqrt{\lVert\bp t -\bp r \rVert_{\parallel}^2 + \,(2s + \delta_t+\delta_r)^2}
\label{eq:dc_antenna}
\end{equation}
where $\lVert\cdot\rVert_{\parallel}$ is the distance parallel to the calibration plate. It reduces to the expression of Sec.~\ref{s:method}-\ref{s:method.phase_correction} for $\delta_t = \delta_r = 0$. We denote $\Delta\delta = \delta_r - \delta_t$ as the difference in height between the transmitter and receiver array heights in the following.

In auto-calibration, the distance of the calibration target $s$ is unknown. By (\ref{eq:dc_antenna}) the plate distance and the heights contribute to the path length only in a coupled form as $s + \frac{1}{2} (\delta_t + \delta_r)$. Therefore, the individual values for $s, \delta_t$ and $\delta_r$ cannot be estimated, as, for instance, varying the height of one array can be compensated by moving the other array to preserve the sum for a fixed plane distance $s$, \ie, $\delta_t + \delta_r=\text{const}$. That is, the difference value $\Delta\delta$ is \emph{not observable} when using a plate as calibration object. We, however, can observe the sum $\delta_t + \delta_r$, and use it as average height shift for the two arrays.

We fit the arrays using the loss of (\ref{eq:loss}) and an analytic model of the calibration plate, with all 64 frequencies. With the plate's height $s$ fixed to a manually measured value, one common height for both arrays is determined as $\delta_t=\delta_r = 6.2$\,mm. As expected from our theoretical deduction, fitting all three parameters $s, \delta_t$ and $\delta_r$ yields constant loss values around $10^{-6}$, while, \eg, $\Delta\delta$ varies over $\pm30$\,mm.

\emph{One Sphere.} Assuming the sphere to be a point $\bp c$ with radius $0$, we get the path length $d(\bp t, \bp r) = \lVert \bp  t - \bp c\rVert + \lVert \bp c - \bp r\rVert$. Varying the height of the transmitter array only affects $\norm{\bp t- \bp c}$, while varying the receiver array only alters $\norm{\bp c-\bp r}$. Moving the transmitter array back by $\delta_t \ll \lVert \bp t-\bp c\rVert$ lengthens the transmitter leg by approximately $\delta_t\cos\vartheta_t$, and moving the receiver row back by $\delta_r \ll \lVert \bp c-\bp r\rVert$ lengthens the receiver leg by $\delta_r\cos\vartheta_r$, where $\vartheta_t$ ($\vartheta_r$) is the angle between the line from the transmitter (receiver) to $\bp c$ and the array normal (see Appendix~\ref{app:C}). This yields
\begin{equation}
      \frac{\partial d}{\partial \delta_t} = \cos\vartheta_t(\bp t),
      \qquad
      \frac{\partial d}{\partial \delta_r} = \cos\vartheta_r(\bp r).
  \label{eq:sphere_difference}
\end{equation}

The system phase offsets $a_t, b_r$ from Sec.~\ref{s:method}-\ref{s:method.observability} add to the phase $\phi^p(\bp t,\bp r)$ related to the path only, yielding the overall system phase $\phi^{\text{total}}(\bp t,\bp r)$ in a first order approximation
\begin{align}
\label{eq:one_sphere_antenna_shift}
  \phi^p(\bp t,\bp r) &\approx \frac{2\pi f}{c_0}\bigl[d_0(\bp t,\bp r) + \delta_t\cos\vartheta_t(\bp t) + \delta_r\cos\vartheta_r(\bp r)\bigr], \notag\\ 
  &\text{where }\phi^{\text{total}}(\bp t,\bp r) =  \phi^p(\bp t,\bp r) + a_t + b_r, 
\end{align}
where $d_0$ is the path length for $\delta_t = \delta_r = 0$. The height term $\frac{2\pi f}{c_0}\delta_t\cos\vartheta_t(t)$ and the offset $a_t$ solely depend on the given transmitter. As the measurement contains only their sum, changing $\delta_t$ by $\Delta_t$ and $a_t$ by $-\frac{2\pi f}{c_0}\Delta_t\cos\vartheta_t(t)$ compensate each other. The same holds for the receiver parameters $\delta_r$ and $b_r$. Consequently, $\delta_t$ and $a_t$ cannot be estimated independently. When moving to a sphere with radius $>0$, the point of reflection depends on $\bp t$ and $\bp r$, which adds a small non-separable component; see Appendix~\ref{app:B}. 

When using the sphere to estimate the transmitter and receiver array heights, fixing the single sphere at its manually measured position, a common height at $\delta = \delta_t = \delta_r = 4.2$\,mm is determined only weakly, \ie, the loss varies only marginally, making the optimization less robust. 

\emph{Two spheres.} Each signal via one of the spheres behaves as in (\ref{eq:sphere_difference}, \ref{eq:one_sphere_antenna_shift}). The two signals, however, pass through the same antennas, so they carry the same offsets and add in one complex value:
\begin{equation}
    M(t, r) = e^{-j(a_t + b_r)}\bigl(s_1 + s_2\bigr), \qquad s_i = |s_i|e^{-j\phi^p_i(\bp t,\bp r)},
\end{equation}
where $\phi^p_i$ is from (\ref{eq:one_sphere_antenna_shift}) for sphere $i$. A change $\Delta_t$ of the transmitter height shifts the signal $i$ by $\frac{2\pi f}{c_0}\Delta_t\cos\vartheta_{t,i}(\bp t)$. The two shifts differ, because the transmitter sees the two spheres under different angles. The offset $a_t$, in contrast, shifts both returns by the same phase. Changing $a_t$ can therefore not compensate for the two different shifts. The separability of the phase with respect to transmitter and receiver resulting from the complex signal addition is given only for equal amplitude, \ie, $\abs{s_1}=\abs{s_2}$. In practice, we have $\abs{s_1}\neq\abs{s_2}$, \ie, the phase is not separable, making $\Delta\delta$ \emph{observable}; see Appendix~\ref{app:B}.

Using two spheres as calibration targets, we optimized for $\delta_t$ and $\delta_r$ together with the $x$ and $z$ position of both spheres, while their $y$ positions are fixed. For the optimization of $\delta_t, \delta_r$ and the spheres' $x-z$ position we observe a suitable loss variation \eqref{eq:loss} 
that places the phase centers at $\delta_t = 3.0$\,mm and $\delta_r = 9.4$\,mm.

In the following, we fix the optimized transmitter and receiver heights from the two-sphere setting during auto calibration. As a specific result, the accuracy of the two-sphere pose calibration improves from $3.4$\,mm for $\delta_t=\delta_r=0$ to $0.7$\,mm for the optimized height values. Fig.~\ref{fig:bpa_recons}, left column, Fig.~\ref{fig:int_histograms}, left column, and Table~\ref{tab:recon-quality}, rows 1 and 2, show further results comparing unoptimized and optimized phase centers.

\subsection{Observability of Candidate Targets}
\label{s:results.identifiability}
We evaluated the candidate calibration object types using (\ref{eq:obsv_phase}) on our array ($n_T = 10$, $n_R = 31$) at the band center $f_c = 252.5$ GHz.

Table~\ref{tab:identifiability_tab} shows the RMS observable phase ($\phi_{\text{obs}}$) produced by a 1 mm pose error (1$^\circ$ for the tilt). The results follow the findings of Sec.~\ref{s:method}-\ref{s:method.observability}, a point scatterer gives exactly zero observability, the plate is well observed in height and tilt, a sphere's observable phase increases with the sphere's radius.

\begin{table}[!h]
    \centering
    \resizebox{0.8\columnwidth}{!}{%
    \begin{tabular}{lll}
        \hline
        Target & Parameter & $\phi_{\text{obs}}$ [rad/mm] \\
        \midrule
        Point Scatterer  & lateral & 0.0 \\
        Plane (infinite) & height & 0.1701 \\
        Plane (infinite) & tilt & 0.1055 (rad/deg) \\
        Sphere, $R=10$\,mm & lateral & 0.0020 \\ 
        Sphere, $R=20$\,mm & lateral & 0.0041 \\
        Sphere, $R=50$\,mm & lateral & 0.0115 \\
        \bottomrule
    \end{tabular}
    }
    \caption{Observable phase (\ref{eq:obsv_phase}) of calibration target with a single signal path, for a 1 mm pose error at $f_c = 252.5$ GHz.}
    \label{tab:identifiability_tab}
\end{table}

As the interaction concept based on ANOVA derived in Sec.~\ref{s:method}-\ref{s:method.observability} formally relies on a single path per transmitter-receiver pair, we experimentally compare the calibration plate results for two multi-target settings, using 1) a dense grid of point scatterers as an alternative for the analytic representation of the calibration plate, and 2) two spheres as calibration targets; see Table~\ref{tab:identifiability_multiple_tab}. 
For a single return the phase change is $\frac{2\pi f}{c_0} \Delta d$ and needs no unwrapping. However, for multiple returns, the phase change is the phase of a complex sum of the signals, which wraps around at $\pm \pi$. The interaction (\ref{eq:interaction}) works on phase values only and a $2\pi$ jump would be falsely interpreted as an interaction; thus, we need the phase to be unwrapped first. Unit phasors avoid this, because $e^{j2\pi} = 1$. A phase change is separable, $\Delta\phi = g(t) + h(r)$, exactly if the matrix of unit phasors $e^{j\Delta\phi(t,r)} = e^{jg(t)}e^{jh(r)}$ has rank one. We therefore compute its best rank-one approximation with the singular value decomposition (SVD), normalize it to unit modulus, since the phase offsets have no amplitude, and use the RMS phase of the residual. For a small change this would be equivalent to (\ref{eq:obsv_phase}).

The calibration plate modelled with 3.45 million point scatterers ($0.25$\,mm grid spacing for a $400\times538$\,mm plate) gives $\phi_{\text{obs}} = 0.1701$~rad/mm in height, the same as for the analytic plate model; see Table~\ref{tab:identifiability_tab}. Note that, while individual point scatterers are not observable, the observability of the extended surface is given due to the coherent sum of their signal contributions. 

The two spheres are $60.3$\,mm apart and deliver  the most observable target, although each sphere alone is only weakly observable. Both the ANOVA and SVD measures agree as long as no phase wraps (Table~{\ref{tab:identifiability_multiple_tab}}, up to $0.3$\,mm). At $1$\,mm the phase of the channels wraps, and (\ref{eq:interaction}) gives $1.12$\,rad/mm against $0.72$\,rad/mm.

\begin{table}[!h]
    \centering
    \resizebox{0.8\columnwidth}{!}{%
    \begin{tabular}{llll}
        \hline
        Target & Error &ANOVA & SVD \\
        \midrule
        Plate (3.45 M points)  & 0.1 mm & 0.171 & 0.171 \\
         & 1 mm & 0.170 & 0.170 \\
         \midrule
        Two spheres & 1 $\mu$m & 0.7843 & 0.7843 \\
         & 10 $\mu$m & 0.7721 & 0.7721 \\
         & 100 $\mu$m & 0.6974 & 0.6974 \\ 
         & 1 mm & 1.1272 & 0.7231 \\
        \bottomrule
    \end{tabular}
    }
    \caption{Observable phase [rad/mm] of references with several returns. SVD: RMS residual phase after the separable fit of $e^{j \Delta \phi(t, r)}$, no unwrapping}
    \label{tab:identifiability_multiple_tab}
\end{table}

\subsection{Back-Projection Algorithm Reconstruction Quality}
\label{s:results.bpa_recons}

\begin{figure*}[!ht]
    \centering
    \includegraphics[width=\linewidth]{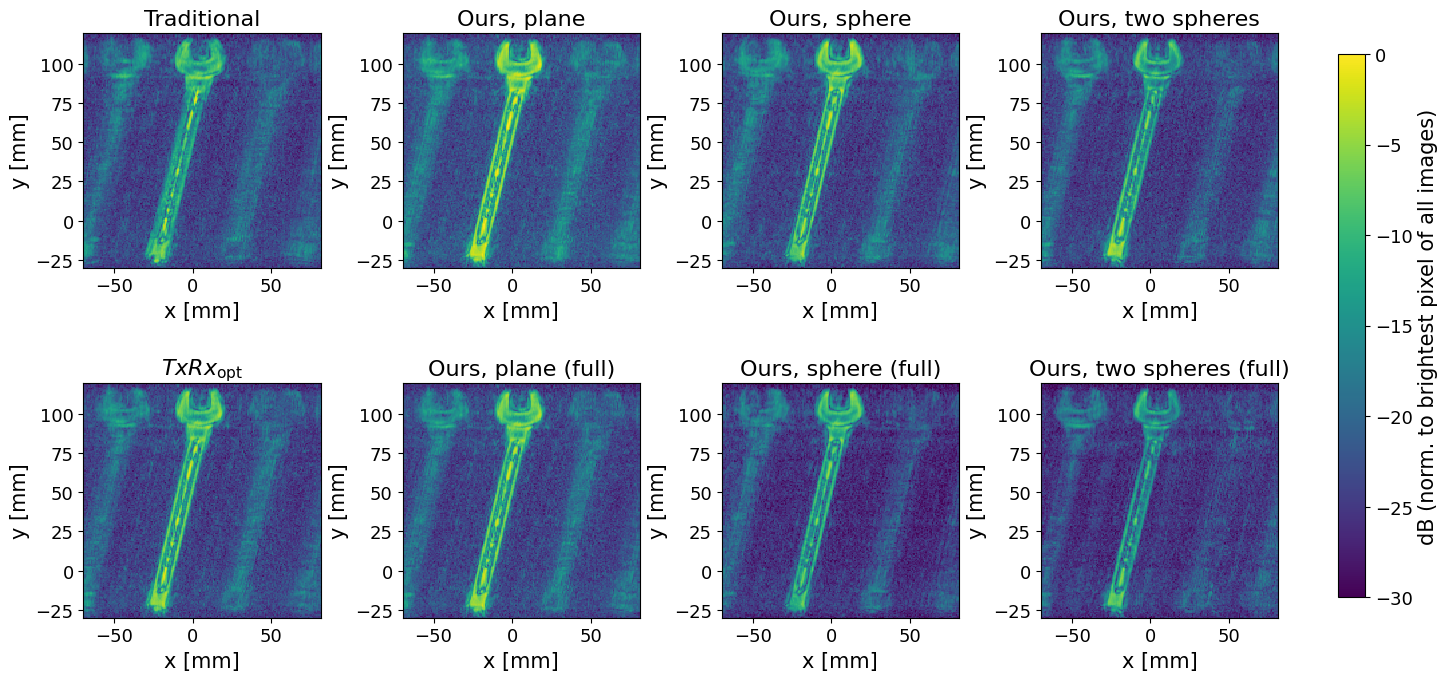}
    \caption{Column peak $\max_z |R(\bm{g})|$ of the wrench for different calibration settings; 0 dB is the brightest pixel across all images. Top: conventional calibration and our auto-calibration with a plate, a sphere and two spheres. Bottom: conventional calibration with the fitted phase centers, and our auto-calibrations without the separable constraint (full).}
    \label{fig:bpa_recons}
\end{figure*}

\begin{figure}[!h]
    \centering
    \includegraphics[width=\linewidth]{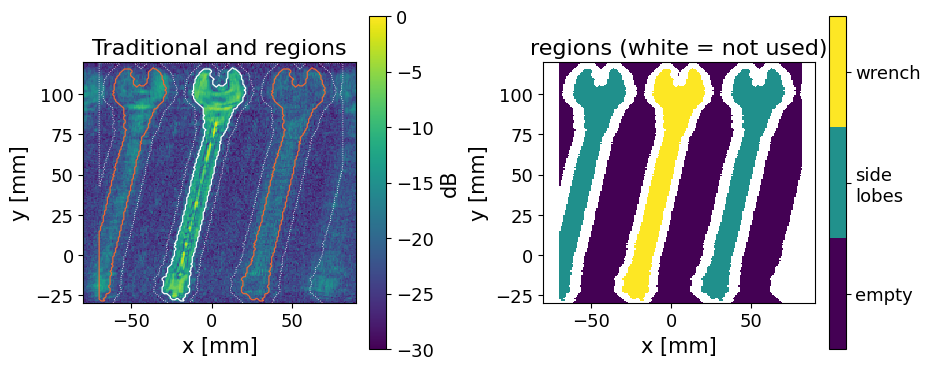}
    \caption{Regions used in Table~\ref{tab:recon-quality}. Left: conventional image with the borders of the regions. Right: wrench mask, side lobes (the mask moved by ±49 mm in x) and empty background; white pixels are not used.}
    \label{fig:mask}
\end{figure}

\begin{figure*}[!h]
    \centering
    \includegraphics[width=\linewidth]{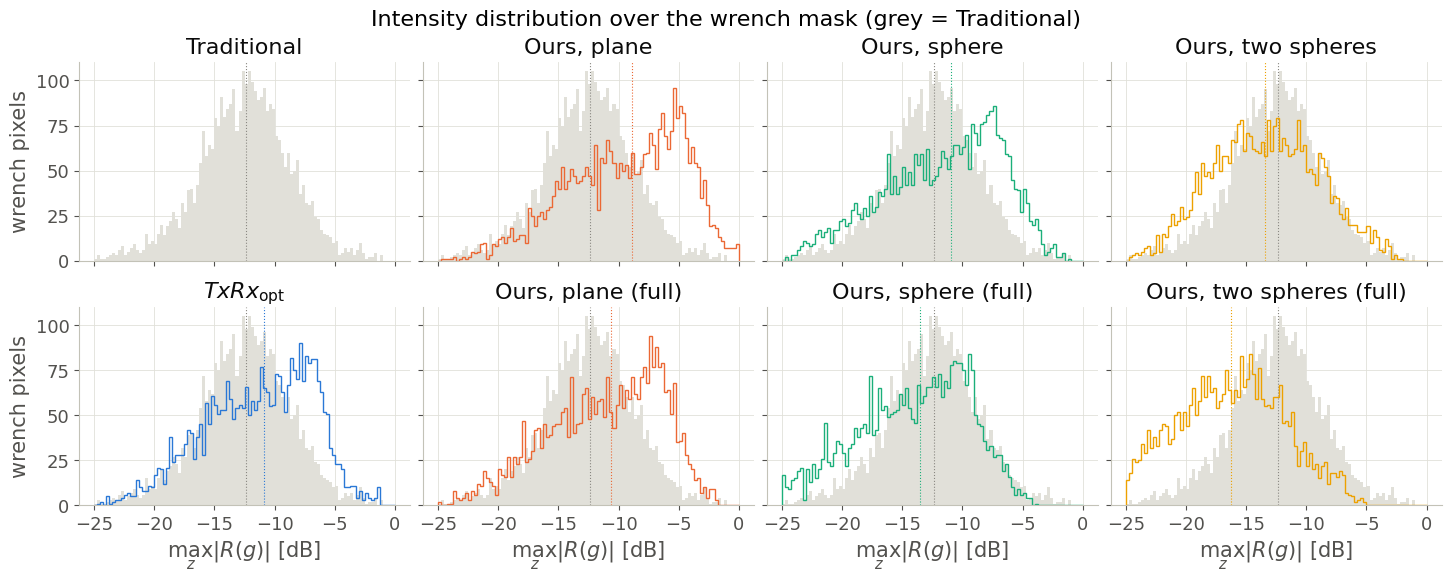}
    \caption{Distribution of the column peaks over the wrench mask for each calibration (coloured), against the conventional calibration (grey).}
    \label{fig:int_histograms}
\end{figure*}

To assess the impact of our automatic calibration approach on improving the phase centers and the separable phase offsets, we compare BPA results for a complex target object.
We compared the BPA reconstructions of a metallic wrench, where we take $780$ measurements at various conveyor belt positions using the line sensor described in Sec.~\ref{s:results}-\ref{s:results.system}, and reconstruct with a SAR algorithm on a grid with $200\times200\times100$ voxels. 

We compare various calibration settings with the traditional calibration technique (\ref{eq:calibration}) in Sec.~\ref{s:method}-\ref{s:method.phase_correction} in Fig.~\ref{fig:bpa_recons} and Table~\ref{tab:recon-quality}. The baseline is the conventional calibration (\ref{eq:calibration})-(\ref{eq:reconst_compensation_reformulated}) with the original array geometry (called \textbf{Traditional}). $\mathbf{T_xR_x}_{\text{opt}}$ is the same calibration with the phase centers of Sec.~\ref{s:results}-\ref{s:results.phasecenters}. Our auto calibration method based on  the separability constraint uses calibration targets \textbf{plate}, \textbf{sphere}, and \textbf{two spheres}. 
The results labeled as \textbf{full} use the full matrix of optimized phase offsets (\ref{eq:phaseoffset-full}), while \textbf{sep} indicates our proposed approach of the phase offsets $A_t, B_r$ separated for transmitters and receivers (\ref{eq:separable_extraction}).

Each volume is reduced to the maximum correlation magnitude map, defined as the column peak $\max_z |R(\bm{g})|$ (\ref{eq:cross-correlation}) in dB. All magnitudes are normalized relative to the brightest pixel across all images, so the images have a common scale. The comparison uses three regions (Fig.~\ref{fig:mask}): the \textbf{wrench mask}, the \textbf{side lobes}, and the \textbf{empty background}. Further details on the mask generation are given in Appendix~\ref{app:D}.

Table~\ref{tab:recon-quality} reports the peak, the mean power over the wrench, the gain (median over the wrench pixels of the difference to the baseline reconstruction), the fraction of wrench pixels with larger magnitude than in the corresponding baseline pixel's value, the target-to-background ratio (TBR, wrench to empty background) and target-to-sidelobe ratio (TSLR, wrench to sidelobes), both ratios refer to mean power, and the flatness measured as the robust standard deviation ($1.4826\times$ median absolute deviation) of  $\hat z(x,y) =\arg\max_z \abs{R(\bp g)}$ relative to a fitted plane. We interpolate $\abs{R(\bp g)}$ along $z$ around its maximum to obtain the height with sub-voxel precision.

The auto-calibration with the plate gives the best result on every magnitude measure. Using that, the wrench's reconstruction is significantly improved by $3.4$\,dB compared to the conventional calibration, the magnitude increases at $79 \%$ of its pixels, and the TBR rises from $12.6$ to $15.0$\,dB. About $1.2$\,dB of this gain comes from the phase centers alone (${T_xR_x}_{\text{opt}}$), and so does most of the improvement of the TSLR ($7.8$\,to $9.1$\,dB, plate $9.3$\,dB). The sphere gains $1.1$\,dB and gives the lowest flatness deviation ($0.62$\,mm). Surprisingly, the two-sphere target, the most observable one, gives the worst reconstruction results ($-1.1$\,dB, $41 \%$ improved pixels, flatness deviation $0.91$). Therefore, in general, while the observability analysis states that the pose of a calibration target can be identified, this does not necessarily indicate the calibration target achieves good reconstruction results. 

The separability constraint is essential, without it the gain drops by $1.8, 2.4$ and $2.8$\,dB for the plate, the sphere, and the two spheres, respectively; see 3$^\text{rd}$ block in Table~\ref{tab:recon-quality}. The plate with the unconstrained phase ($+1.5$\,dB) is hardly better than the conventional calibration with the optimized $T_xR_x$-heights ($+1.2$\,dB). Fig.~\ref{fig:int_histograms} shows that the gain improves the overall magnitude distribution for the wrench, not only a few bright pixels.

\begin{table}[!h]
\centering
\small
\setlength{\tabcolsep}{2pt}
\begin{tabular}{lrrrrrrr}
\toprule
Calibration & Peak & Mean & TBR & TSLR & Gain & $\uparrow$\,Px. & Flatness \\
            & [dB] & [dB]  & [dB] & [dB] & [dB] & [\%]   & [mm] \\
\midrule
Traditional               & $-1.14$ & $-10.92$ & $12.62$ & $7.78$ & ---     & ---    & $0.67$ \\
${T_xR_x}_{\text{opt}}$              & $-1.27$ & $-9.41$ & $14.21$ & $9.11$ & +1.18  & 66\%   & $0.72$ \\ \midrule
Plate sep                 & $\mathbf{0.00}$ & $\mathbf{-7.30}$ & $\textbf{15.04}$ & $\textbf{9.25}$ & $\mathbf{+3.36}$ & $\textbf{79\%}$ & $0.69$ \\
Sphere sep                & $-1.19$ & $-9.46$ & $14.06$ & $8.59$ & $+1.07$ & $61\%$ & $\mathbf{0.62}$ \\
2 spheres sep             & $-2.20$ & $-11.27$ & $12.67$ & $7.91$ & $-1.05$  & $41\%$  & $0.91$ \\
\midrule
Plate full      & $-1.96$ & $-9.11$ & $14.33$ & $9.02$ & $+1.52$ & $66\%$ & $0.77$ \\
Sphere full               & $-3.86$ & $-11.99$ & $13.32$ & $8.34$ & $-1.37$ & $35\%$ & $0.67$ \\
2 spheres full          & $-5.20$ & $-14.11$ & $10.57$ & $7.14$ & $-3.81$ & $18\%$  & $0.95$ \\
\bottomrule
\end{tabular}
\caption{Reconstructions of the wrench. Peak and Mean in dB relative to the brightest pixel of all images. Gain: median per-pixel difference to Traditional. $\uparrow$\,Px.: fraction of wrench pixels with a larger magnitude than in Traditional. TBR, TSLR: wrench to empty background and to side lobes. Flatness: robust spread of the heights around a fitted plane. ${T_xR_x}_{\text{opt}}$: conventional calibration with the phase centers of Sec.~\ref{s:results}-\ref{s:results.phasecenters}. full: our pose without the separable constraint}
\label{tab:recon-quality}
\end{table}

\subsection{Scene Parameter Detection}
In order to mirror the physical calibration process of the real target measurements, \cite{saleh2026direct} integrated a perfectly aligned, simulated calibration plate into their differentiable forward model. 
Our approach extracts and removes the unknown phases from the target measurement, allowing a direct comparison of the simulated and real measurements without simulating the calibration process explicitly.

Table~\ref{tab:param_detection} shows that both calibrations locate the objects to a fraction of the wavelength ($1.19$\,mm at $f_c$). For the sphere they are equally accurate, the largest error is $0.25$\,mm with the calibration of \cite{saleh2026direct} and $0.45$\,mm with ours. For the torus our calibration is more consistent, the largest error drops from $1.25$ to $0.48$\,mm, and the mean absolute error from $0.60$ to $0.31$\,mm. Neither calibration is better at every position.

\begin{table}[!h]
\centering
\begin{tabular}{@{}llrrrr@{}}
\toprule
Target & Calibration & Pos.~1 & Pos.~2 & Pos.~3 & Pos.~4 \\
       &             & [mm]   & [mm]   & [mm]   & [mm]   \\
\midrule
Sphere & Traditional & \textbf{$-$0.05} & \textbf{+0.05} & $-$0.25          & $-$0.095          \\
       & Auto      & \textbf{$-$0.05} & +0.45          & \textbf{$-$0.15} & \textbf{+0.075}   \\
\midrule
Torus  & Traditional & \textbf{$-$0.05} & \textbf{$-$0.45} & $-$0.65        & +1.25             \\
       & Auto      & +0.25            & +0.48            & \textbf{+0.45} & \textbf{+0.05}    \\
\bottomrule
\end{tabular}
\caption{The table shows the errors in the estimated $x$-positions (mm) predicted in \cite{saleh2026direct} when simulating the calibration process, compared to our method.}
\label{tab:param_detection}
\end{table}

The advantage of our calibration is in the procedure. The calibration is no longer part of the simulation, no random phases have to be generated or stored, and no plate has to be simulated at an assumed pose. The measurement is calibrated once and can then be compared to any simulation.

\section{Conclusion}

In this work, we introduced an automatic inverse simulation-based calibration framework for mm-wave MIMO-SAR systems. A central contribution is the exploitation of the additive separability of hardware-induced phase offsets as a structural constraint enabling the joint estimation of system phase offsets and calibration target pose from a single measurement. Specifically, at each frequency, the system phase offset is modeled as the sum of a transmitter-specific and a receiver-specific term. By replacing conventional analytical phase calibration models with high-fidelity simulations of arbitrary calibration targets, we exploit this constraint to distinguish hardware-induced phase offsets from pose-induced phase discrepancies. For a given calibration target and measurement geometry, the observability of pose perturbations depends on whether they induce a non-separable phase component across transmitter and receiver positions. We further demonstrated how the same observability criterion can be exploited to estimate the effective phase centers of the antennas using a two-sphere calibration target.

On a $235–270$\,GHz MIMO-SAR system, automatic calibration using a planar plate yielded the best reconstruction of a metallic wrench. Compared with conventional calibration, the correlation magnitude over the object increased by $3.4$\,dB, with $79\%$ of the object pixels exhibiting higher values, while the target-to-background ratio improved by $2.4$\,dB. Moreover, our approach is on par with prior reconstruction-free parameter estimation approaches~\cite{saleh2026direct}. These findings demonstrate the potential of combining high-fidelity inverse simulation with hardware-specific structural constraints to enable accurate and flexible MIMO-SAR calibration with reduced requirements on the precise knowledge of the calibration target placement or on the systems component characteristics and positioning.

\section*{APPENDIX}
\label{s:Appendix}

\subsection{Proof of (\ref{eq:disc_to_cont})}
\label{app:A}

The proof uses the fundamental theorem of calculus, 
$$f(b) - f(a) = \int_a^b f'(x)dx$$

\textit{Along the receiver row.} For a fixed transmitter $t$,
\begin{equation}
  \psi(t,r) - \psi(t,r') = \int_{r'}^{r}
  \frac{\partial\psi}{\partial r}(t, \tilde r) d\tilde r \tag{A1}
\end{equation}

Repeat the same for the second transmitter $t'$ and subtract the two lines. The left side becomes the closure of (\ref{eq:closure}):
\begin{equation}
  c_{tt'rr'} = \int_{r'}^{r}\left[
  \frac{\partial\psi}{\partial r}(t,\tilde r) -
  \frac{\partial\psi}{\partial r}(t',\tilde r)\right] d\tilde r \tag{A2}
  \label{eq:A2}
\end{equation}

\textit{Along the transmitter row.} The bracket is again a difference between two points, $t$ and $t'$. It is therefore the integral of its derivative with respect to the transmitter position:
\begin{equation}
  \frac{\partial\psi}{\partial r}(t,\tilde r) -
  \frac{\partial\psi}{\partial r}(t',\tilde r)
  = \int_{t'}^{t}
  \frac{\partial^2\psi}{\partial t \partial r}(\tilde t,\tilde r) d\tilde t \tag{A3}
  \label{eq:A3}
\end{equation}

Substituting (\ref{eq:A3}) into (\ref{eq:A2}) gives (\ref{eq:disc_to_cont}),
\begin{equation*}
  c_{tt'rr'} = \int_{t'}^{t} \int_{r'}^{r}
  \frac{\partial^2\psi}{\partial t \partial r}(\tilde t,\tilde r) d\tilde r d\tilde t
\end{equation*}

The integral runs over the rectangle whose corners are the four
transmitter-receiver locations.

\subsection{Observability of Candidate References}
\label{app:B}

We apply the condition of Sec.~\ref{s:method}-\ref{s:method.observability} to four references. \\

\subsubsection{Ideal point scatterer: not observable}
For a point scatterer at $\bp p$ the path is
\begin{equation}
  d(\bp t,\bp r) = \lVert \bp t - \bp p\rVert + \lVert \bp p - \bp r\rVert
  \tag{B1}
  \label{eq:B1}
\end{equation}

The first term depends on the transmitter only and the second on the receiver only. This holds for every position $\bp p$. If the point moves from $\bp p$ to $\bp p'$, the path changes by
\begin{equation*}
  \Delta d =
  \bigl[\lVert \bp t - \bp p'\rVert - \lVert \bp t - \bp p\rVert\bigr] +
  \bigl[\lVert \bp p' - \bp r\rVert - \lVert \bp p - \bp r\rVert\bigr]
\end{equation*}
which is again a transmitter term plus a receiver term. The mixed derivative is zero, for any displacement and any antenna position. The calibration compensates the pose error completely, the pose of a point scatterer is not observable with any array. \\

\subsubsection{Planar reflector: observable}
$d(\bp t, \bp r) = F(x_t - x_r)$ with $F(u) = \sqrt{u^2 + 4s^2}$, if transmitter and receiver are displaced in $x$-direction; see also Fig.~\ref{fig:cal_reconstruction}. The height sensitivity $\partial d/\partial s = 4s/\sqrt{u^2 + 4s^2}$ has the mixed derivative
\begin{equation*}
  \frac{\partial^2}{\partial x_t\partial x_r} \frac{\partial d}{\partial s}
  = \frac{4s (4s^2 - 2u^2)}{(u^2 + 4s^2)^{5/2}},
  \qquad u = x_t - x_r
\end{equation*}
which is positive for $\lvert x_t - x_r\rvert < \sqrt{2} s$. Our array
has $\lvert x_t - x_r\rvert \le 0.34$\,m and the plate is at $s \approx 0.345$\,m, therefore a planar reflector is observable in our setup. \\

\subsubsection{Sphere: observable (for positive radius)}
The specular point depends on the bistatic geometry, $d(\bp t, \bp r) \approx \lVert \bp t-\bp c\rVert + \lVert \bp c-\bp r\rVert - 2R\cos(\vartheta_b(\bp t, \bp r)/2)$, where $\bp c$ is the sphere center, $R$ the sphere radius and $\vartheta_b$ the bistatic angle at $c$ between the directions to the transmitter and to the receiver. The first two terms are exactly separable, so all of the observability resides in the last term, whose magnitude is proportional to $R$. \\

\subsubsection{Two Scatterers: observable through their interference}
A single point is not observable but two points are. While along each propagation path, the phase contributions add, i.e., the corresponding unit phasors multiply, the returns from distinct scatterers superpose by addition of their complex amplitudes. The phase of the resulting sum can therefore vary across transmitter–receiver pairs in a way that cannot be represented by separate transmitter and receiver phase offsets.

Let the two returns be $s_i(\bp t,\bp r) = |s_i|\,e^{-jk\,d_i},\, k=\frac{2\pi f}{c_0}$ for points $\bp p_i,\, i = 1, 2$, with $d_i$ as in (\ref{eq:B1}). The phase of each return is separable with respect to the transmitter and the receiver. With the amplitude ratio $\rho = |s_2|/|s_1|$ between the two returns and the interference phase $\psi = k(d_1-d_2)$, the sum is
\begin{equation}
    S = s_1 + s_2 = s_1\,(1+\rho e^{j\psi}) \text{ and }
  \arg(S) = \underbrace{\arg(s_1)}_{\text{separable}} + G(\psi), \notag
\end{equation}
where $G(\psi) = \arg(1+\rho e^{j\psi})$.
The phase $\arg(s_1)$ of the return $s_1$ is separable. Additionally, $\psi$ is separable as $d_1$ and $d_2$ are both separable, and can be written as
$$\psi(\bp t, \bp r) = u(\bp t) + v(\bp r).$$

Assume that the amplitude ratio $\rho$ does not depend on $t$ and $r$. Then $G$ depends on the antennas only through $\psi$.
$$G(\psi(\bp t, \bp r)) = G(u(\bp t) + v(\bp r))$$
$$\frac{\partial}{\partial t} G(u(\bp t) + v(\bp r)) = G'(u(\bp t) + v(\bp r))\cdot u'(\bp t)$$
\begin{equation*}
    \frac{\partial^2}{\partial t \partial r} G(u(\bp t) + v(\bp r)) = G'' (u(\bp t) + v(\bp r))\cdot u'(\bp t)\cdot v'(\bp r).
    \tag{B2}
    \label{B2}
\end{equation*}
Since $G(\psi) = \arg(1 + \rho e^{j \psi}) = \operatorname{Im} \ln (1 + \rho e^{j \psi})$, taking the derivative of $G(\psi)$ yields
$$
G'(\psi) = \operatorname{Re} \frac{\rho e^{j\psi}}{1 + \rho e^{j \psi}} = \frac{\rho(\rho + \cos \psi)}{1 + 2 \rho \cos \psi + \rho^2}.
$$
The last equivalence results from multiplying the numerator and denominator by the conjugate $1 + \rho e^{-j \psi}$ and reading out the real part.

Taking the second derivative, we get
\begin{equation*}
    G''(\psi) = - \frac{\rho(1 - \rho^2) \sin \psi}{(1 + 2 \rho \cos \psi + \rho^2)^2}.
    \tag{B3}
    \label{B3}
\end{equation*}
from (\ref{B2}) and (\ref{B3})
\begin{align}
\notag
    \frac{\partial^2 \arg S}{\partial t \partial r} &= G''(\psi)u'(\bp t)v'(\bp r) \\
    &= - u'(\bp t)v'(\bp r)\frac{\rho(1 - \rho^2) \sin \psi}{(1 + 2 \rho \cos \psi + \rho^2)^2} \tag{B4}
\end{align}

Therefore, the phase of the sum of two scatterers is separable only if:
\begin{itemize}
\item $\rho = 0$ or $\rho = \infty$: There is no second scatterer
\item $u'(t) = 0$: The interference phase $\psi = k(d_1-d_2)$ and, thus, $d_1 - d_2$ is independent from the transmitter position, which is not possible for distinct scatterer locations
\item $v'(r) = 0$: The same holds for the receiver position
\item $\sin \psi = 0$: $\psi$ is constant (similar to previous conditions)
\item $1 - \rho^2 = 0:$ $\rho = 1$, the two scatterers are equally strong
\end{itemize}

This shows that the response of two scatterers is observable, with an exception of the responses having equal amplitudes. In our system, the antenna pattern and spreading insures any two returns are unequal, which makes two scatterers observable as targets.

\subsection{Proof of (\ref{eq:sphere_difference})}
\label{app:C}

\begin{figure}[!h]
    \centering
    \includegraphics[width=0.8\linewidth]{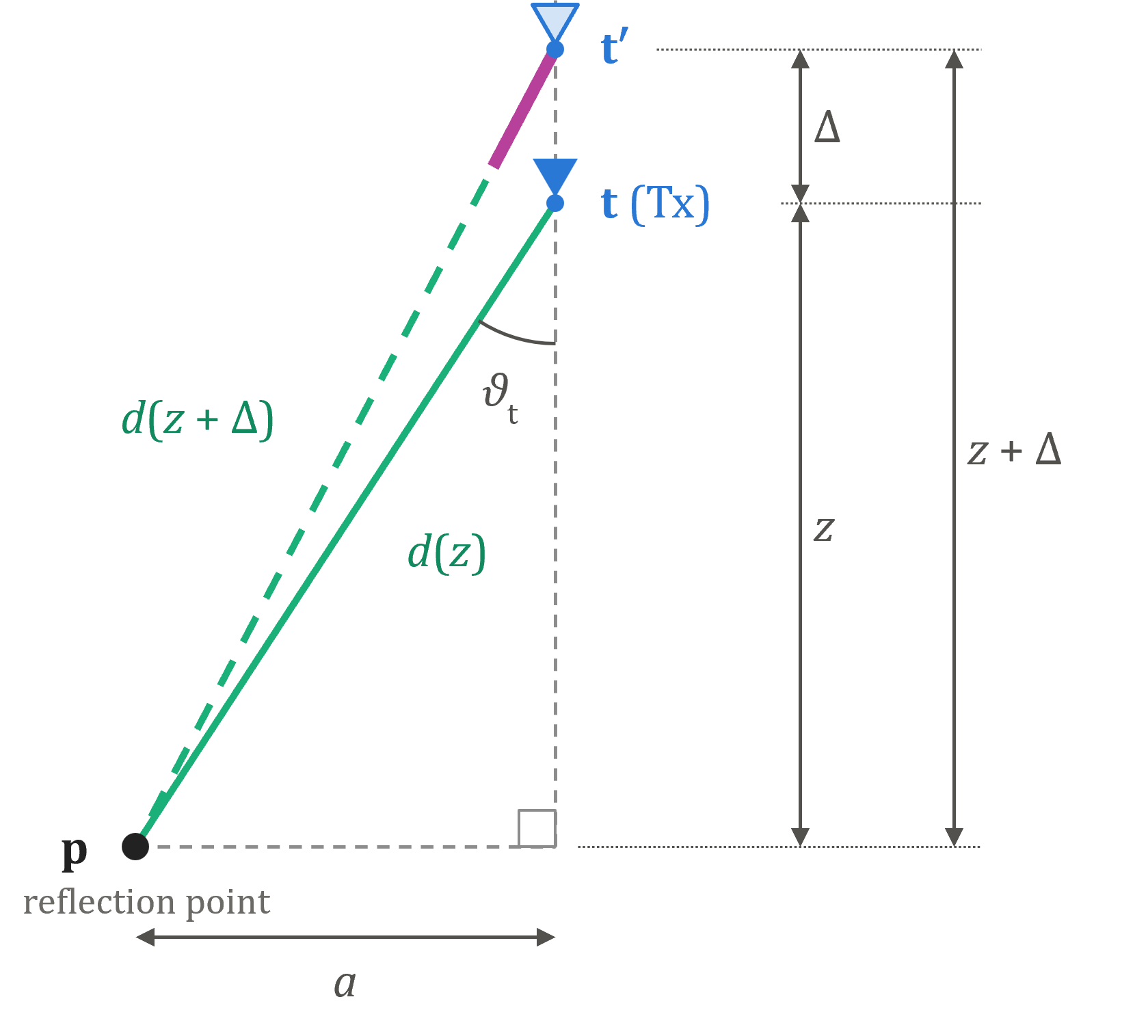}
    \caption{The effects of moving a transmitter up by $\Delta$.}
    \label{fig:antenna-center-proof}
\end{figure}

For a distance from an antenna to the reflection point $\bp p$, with lateral offset $a$ and normal distance $z$ (Fig.~\ref{fig:antenna-center-proof}), $d(z) = \sqrt{a^2 + z^2}$.

Moving the $T_x$ up by $\Delta$, the horizontal offset $a$ stays the same and $z$ increases to $z + \Delta$, yielding $d(z + \Delta) = \sqrt{a^2 + (z + \Delta)^2}$.

To get the difference, we subtract the two squares ($a^2$ cancels), yielding $d(z+\Delta)^2 - d(z)^2 = (z + \Delta)^2 - z^2 = 2z\Delta + \Delta^2$.
Writing the left side as $(d(z+\Delta)-d(z))(d(z+\Delta)+d(z))$, the difference is then:
\begin{equation}
    d(z+\Delta)-d(z) = \frac{2z\Delta + \Delta^2}{d(z+\Delta)+d(z)}
    \tag{C1}
\end{equation}

\begin{align}
    \PD{d}{\Delta} &= \lim_{\Delta\rightarrow 0}\frac{d(z+\Delta)-d(z)}{\Delta} \notag\\
    &= \lim_{\Delta\rightarrow 0}\frac{2z\Delta + \Delta^2}{(d(z+\Delta)+d(z))\Delta} 
    =\frac{z}{d(z)} = \cos \vartheta_t.
    \tag{C2}
\end{align}

Analogously, we get the result for the receiver.

\subsection{Mask Generation}
\label{app:D}

The wrench statistics of Sec.~\ref{s:results}-\ref{s:results.bpa_recons} are taken over a fixed set of pixels, the wrench mask (white outline of Fig.~\ref{fig:mask}). The mask is computed once, from the baseline reconstruction, and the same pixels are then used for every calibration. It is obtained using the following Alg.~\ref{alg:mask}. 
The side-lobe regions are obtained by an appropriate translation of the wrench mask.

\begin{algorithm}[h]
\caption{Wrench mask generation}
\begin{algorithmic}[1]
  \Require a base reconstruction $R$
  \Ensure  wrench mask $W$, used for all reconstructions
  \State $P(x,y) \gets \max_z \lvert R(x,y,z)\rvert$ in dB
         \Comment{2D image}
  \State $W \gets \{(x,y) : P(x,y) \ge \max P - 15\,\mathrm{dB}\}$
         \Comment{threshold}
  \State $W \gets \Call{Open}{W}$
         \Comment{remove speckle}
  \State $W \gets \Call{LargestRegion}{W}$
         \Comment{keep the wrench only}
  \State $W \gets \Call{Close}{W}$
         \Comment{fill holes}
  \State \Return $W$
\end{algorithmic}
\label{alg:mask}
\end{algorithm}

\section*{ACKNOWLEDGMENT}

We would like to thank Deutsche Forschungsgemeinschaft (German Research Foundation, DFG) - Research Unit 5336: KI-FOR Learning to Sense.

\section*{REFERENCES}
\def\refname{}
\bibliographystyle{IEEEtran}
\bibliography{references}

\begin{IEEEbiography}[{\includegraphics[width=1in,height=1.25in,clip,keepaspectratio]{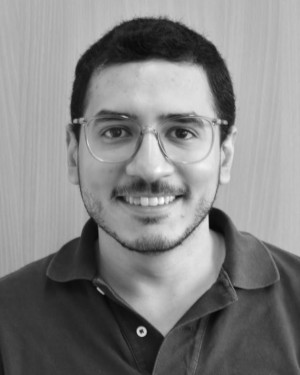}}]{Mohamed Saleh}{\space}received the B.Sc degree in computer and communications engineering from Alexandria University, Egypt, in 2018 and the M.Sc degree in computer science from the University of Bonn, Germany, in 2022. He is currently a PhD student at the University of Siegen, Germany. His research interests include differentiable rendering, machine learning and sensor optimization.
\end{IEEEbiography}

\begin{IEEEbiography}[{\includegraphics[width=1in,height=1.25in,clip,keepaspectratio]{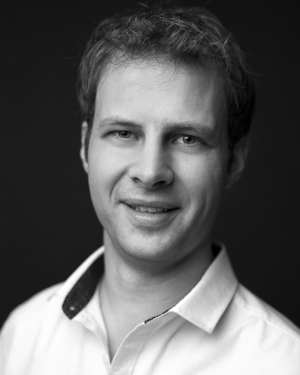}}]{Matthias Kahl}{\space}received the Diploma degree in electrical engineering from the University of Siegen in 2009. He is currently a researcher at the Institute for High Frequency and Quantum Electronics (HQE), University of Siegen. His current research interests focuses on array design, signal processing and image reconstruction in the THz frequency range.
\end{IEEEbiography}

\begin{IEEEbiography}
[{\includegraphics[width=1in,height=1.25in,clip,keepaspectratio]{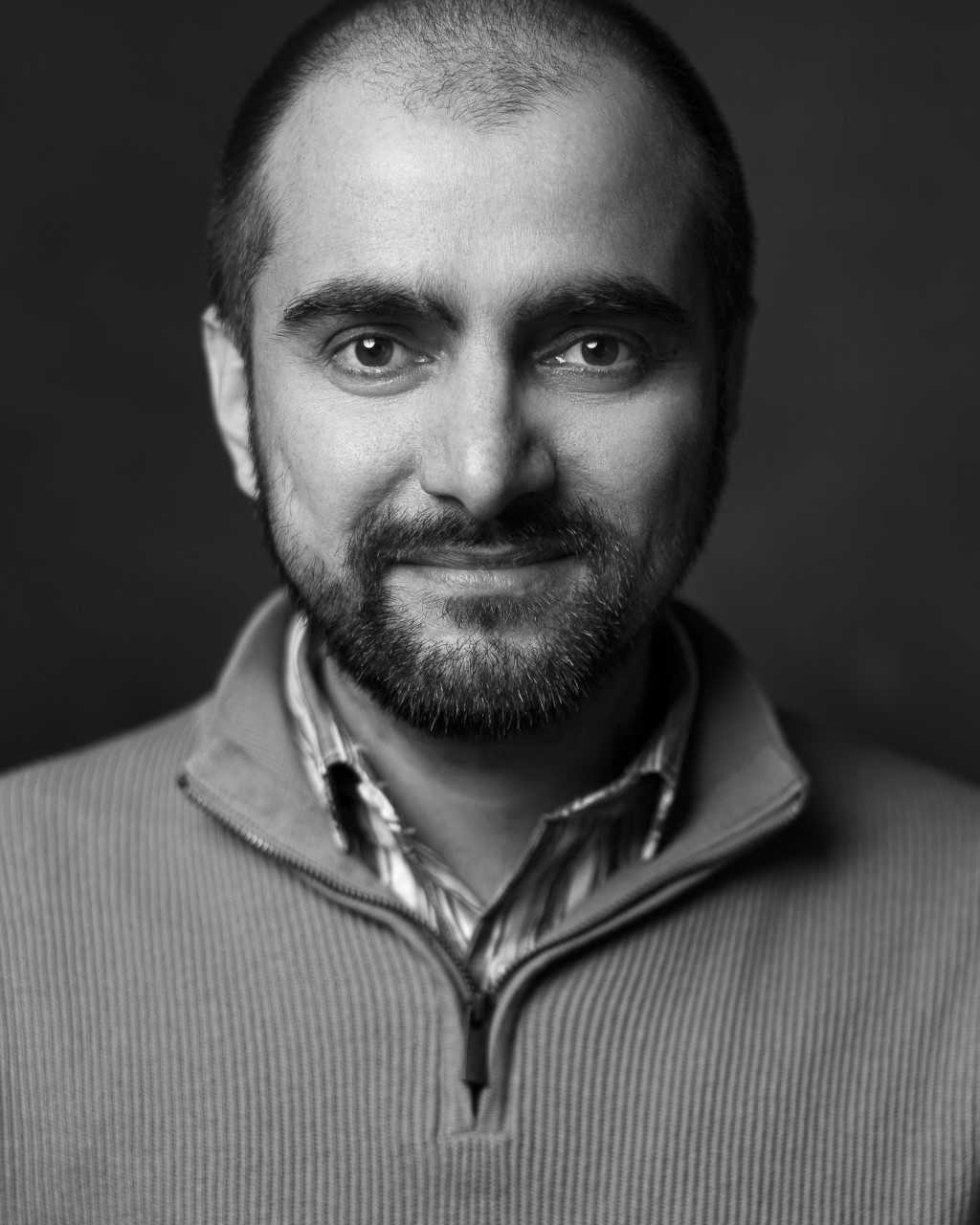}}]{Mohamed Sabir Sultan Nawaz}{\space}received the B.Sc. degree in Electrical (Telecommunication) Engineering from National University of Sciences and Technology, Pakistan, in 2014, and the M.Sc. degree in Communication and Information Technology from the University of Bremen, Bremen, Germany, in 2022. He is currently working toward the Ph.D. degree with the University of Siegen, Siegen, Germany. His research interests include material scattering characterization and optimization of 6G MIMO SAR THz imaging systems. 
\end{IEEEbiography}

\begin{IEEEbiography}[{\includegraphics[width=1in,height=1.25in,clip,keepaspectratio]{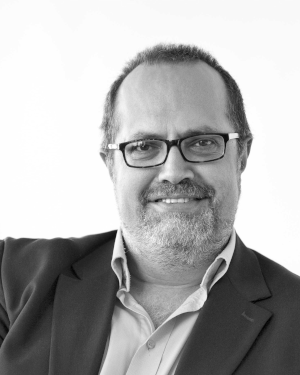}}]{Peter Haring Bol\'ivar}{\space}(Member, IEEE) was born in Mexico City, Mexico in 1969. He studied 1987-1992 electrical engineering at the RWTH Aachen University, Aachen, Germany. 1992-93 he was head of the Rescue Equipment division at Nautica Diesel Europea in Mexico-City. He worked 1993-1996 as a scientific assistant at the Institut für Halbleitertechnik II of the RWTH Aachen on conjugated polymers and femto­second dynamics in semiconductors. From 1997-2001 he was head of ultrahigh-frequency research at the Institut of Semiconductor Electronics at the RWTH Aachen. From 2001-2004 he was head of research (“Oberingenieur”) at this institution with activities in the fields of optoelectronics, ultrafast science, ultrahigh frequency devices, optical data storage and nanotechnology. Since 2004, he is head of the Institute for High Frequency and Quantum Electronics at the University of Siegen. From 2008-2019, he additionally was Vice-Rector for Research of this University. He holds over ten patents, seven book contributions and over 100 peer-review publications and more than 150 international conference contributions.
\end{IEEEbiography}

\begin{IEEEbiography}[{\includegraphics[width=1in,height=1.25in,clip,keepaspectratio]{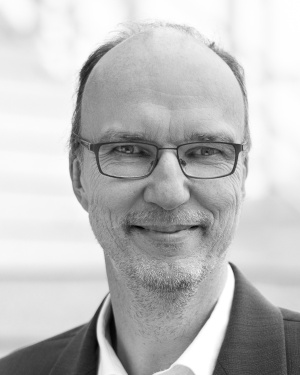}}]{Andreas Kolb}{\space}received the PhD degree from the University of Erlangen, Germany, in 1995. He is currently the head of the Computer Graphics and Multimedia Systems Group, University of Siegen, Germany. His research interests include computer graphics, computer vision and machine learning, specifically real-time (sensor) simulation, processing, and learning-based analysis of sensor data.
\end{IEEEbiography}

\end{document}